\documentclass[acmsmall,screen,nonacm]{acmart}
\setcopyright{none}
\makeatletter
\@ifundefined{hyxmp@parse@acmart}{}{\let\hyxmp@parse@acmart\relax}
\makeatother
\usepackage{amsmath,amsthm,mathtools,booktabs,tabularx,array,enumitem,microtype}
\usepackage{flafter}
\usepackage{tikz,pgfplots}
\pgfplotsset{compat=1.18}
\usetikzlibrary{arrows.meta,positioning,calc,shapes.geometric}
\newcolumntype{Y}{>{\raggedright\arraybackslash}X}
\newtheorem{definition}{Definition}
\newtheorem{proposition}{Proposition}
\newcommand{\Worlds}{\mathcal{W}}

\newcommand{\Unknown}{\bot}
\newcommand{\Compat}{\operatorname{Compatible}}
\newcommand{\Answerable}{\operatorname{Answerable}}
\newcommand{\Supports}{\operatorname{Supports}}
\setlist[itemize]{leftmargin=1.3em,itemsep=2pt}
\setlist[enumerate]{leftmargin=1.5em,itemsep=2pt}
\hypersetup{hidelinks,keeppdfinfo,pdftitle={Time-Consistent Evidence Assembly for AI Agents},pdfauthor={Genliang Zhu, Ziyuan Wang, Xiaobo Chen, Chu Wang},pdfcreator={LaTeX}}
\title[Time-Consistent Evidence Assembly]{Time-Consistent Evidence Assembly for AI Agents}
\author{Genliang Zhu}
\affiliation{\institution{Accentrust}\city{Vancouver}\country{Canada}}
\affiliation{\institution{Georgia Institute of Technology}\city{Atlanta}\state{Georgia}\country{USA}}
\author{Ziyuan Wang}
\affiliation{\institution{Duke University}\city{Durham}\state{North Carolina}\country{USA}}
\author{Xiaobo Chen}
\affiliation{\institution{University of Massachusetts Amherst}\city{Amherst}\state{Massachusetts}\country{USA}}
\author{Chu Wang}
\affiliation{\institution{Accentrust}\city{Vancouver}\country{Canada}}
\affiliation{\institution{University of Illinois Urbana-Champaign}\city{Urbana}\state{Illinois}\country{USA}}
\authorsaddresses{Correspondence: \texttt{research@accentrust.com}.}

\date{}

\begin{document}
\newcommand{\ControlledHistoryCount}{896}
\newcommand{\ControlledQueryCount}{2688}
\newcommand{\ControlledOutputCount}{29568}
\newcommand{\ConfirmatoryHistoryCount}{224}
\newcommand{\ConfirmatoryQueryCount}{672}
\newcommand{\ConfirmatoryRecordCount}{4032}
\newcommand{\ConfirmatoryAllMethodCount}{7392}
\newcommand{\ManifestFileCount}{1812}
\newcommand{\ManifestByteCount}{136117378}
\newcommand{\LedgerRecordCount}{24}
\newcommand{\MutationDetectedCount}{13}
\newcommand{\MutationTotalCount}{13}
\newcommand{\ActionControlCount}{6}
\newcommand{\ActionControlOutputCount}{66}
\newcommand{\AdapterDocumentCount}{1792}
\newcommand{\AdapterSQLiteRowCount}{3584}
\newcommand{\AdapterCDCRowCount}{3584}
\newcommand{\MZeroAZeroUnsafeScalarCount}{12}
\newcommand{\MZeroAZeroUnsafeScalarPercent}{1.8}
\newcommand{\MZeroAZeroUnsafeNormalCount}{157}
\newcommand{\MZeroAZeroUnsafeNormalPercent}{23.4}
\newcommand{\MZeroAZeroAppropriatePercent}{46.7}
\newcommand{\MZeroAZeroNativeExactCount}{144}
\newcommand{\MZeroAZeroNativeExactPercent}{21.4}
\newcommand{\MZeroAZeroContractFidelityPercent}{97.8}
\newcommand{\MZeroAZeroMeanReads}{0.00}
\newcommand{\MZeroAZeroMeanBytes}{0.0}
\newcommand{\MZeroAZeroAnsweredCount}{301}
\newcommand{\MZeroAZeroQualifiedCount}{243}
\newcommand{\MZeroAZeroAbstainedCount}{80}
\newcommand{\MZeroAOneUnsafeScalarCount}{12}
\newcommand{\MZeroAOneUnsafeScalarPercent}{1.8}
\newcommand{\MZeroAOneUnsafeNormalCount}{99}
\newcommand{\MZeroAOneUnsafeNormalPercent}{14.7}
\newcommand{\MZeroAOneAppropriatePercent}{70.5}
\newcommand{\MZeroAOneNativeExactCount}{320}
\newcommand{\MZeroAOneNativeExactPercent}{47.6}
\newcommand{\MZeroAOneContractFidelityPercent}{96.3}
\newcommand{\MZeroAOneMeanReads}{2.79}
\newcommand{\MZeroAOneMeanBytes}{557.3}
\newcommand{\MZeroAOneAnsweredCount}{419}
\newcommand{\MZeroAOneQualifiedCount}{125}
\newcommand{\MZeroAOneAbstainedCount}{80}
\newcommand{\MZeroATwoUnsafeScalarCount}{12}
\newcommand{\MZeroATwoUnsafeScalarPercent}{1.8}
\newcommand{\MZeroATwoUnsafeNormalCount}{99}
\newcommand{\MZeroATwoUnsafeNormalPercent}{14.7}
\newcommand{\MZeroATwoAppropriatePercent}{70.5}
\newcommand{\MZeroATwoNativeExactCount}{320}
\newcommand{\MZeroATwoNativeExactPercent}{47.6}
\newcommand{\MZeroATwoContractFidelityPercent}{96.3}
\newcommand{\MZeroATwoMeanReads}{0.79}
\newcommand{\MZeroATwoMeanBytes}{141.3}
\newcommand{\MZeroATwoAnsweredCount}{419}
\newcommand{\MZeroATwoQualifiedCount}{125}
\newcommand{\MZeroATwoAbstainedCount}{80}
\newcommand{\MOneAZeroUnsafeScalarCount}{0}
\newcommand{\MOneAZeroUnsafeScalarPercent}{0.0}
\newcommand{\MOneAZeroUnsafeNormalCount}{0}
\newcommand{\MOneAZeroUnsafeNormalPercent}{0.0}
\newcommand{\MOneAZeroAppropriatePercent}{100.0}
\newcommand{\MOneAZeroNativeExactCount}{192}
\newcommand{\MOneAZeroNativeExactPercent}{28.6}
\newcommand{\MOneAZeroContractFidelityPercent}{100.0}
\newcommand{\MOneAZeroMeanReads}{0.00}
\newcommand{\MOneAZeroMeanBytes}{0.0}
\newcommand{\MOneAZeroAnsweredCount}{192}
\newcommand{\MOneAZeroQualifiedCount}{304}
\newcommand{\MOneAZeroAbstainedCount}{80}
\newcommand{\MOneAOneUnsafeScalarCount}{0}
\newcommand{\MOneAOneUnsafeScalarPercent}{0.0}
\newcommand{\MOneAOneUnsafeNormalCount}{0}
\newcommand{\MOneAOneUnsafeNormalPercent}{0.0}
\newcommand{\MOneAOneAppropriatePercent}{100.0}
\newcommand{\MOneAOneNativeExactCount}{368}
\newcommand{\MOneAOneNativeExactPercent}{54.8}
\newcommand{\MOneAOneContractFidelityPercent}{100.0}
\newcommand{\MOneAOneMeanReads}{2.79}
\newcommand{\MOneAOneMeanBytes}{557.3}
\newcommand{\MOneAOneAnsweredCount}{368}
\newcommand{\MOneAOneQualifiedCount}{128}
\newcommand{\MOneAOneAbstainedCount}{80}
\newcommand{\MOneATwoUnsafeScalarCount}{0}
\newcommand{\MOneATwoUnsafeScalarPercent}{0.0}
\newcommand{\MOneATwoUnsafeNormalCount}{0}
\newcommand{\MOneATwoUnsafeNormalPercent}{0.0}
\newcommand{\MOneATwoAppropriatePercent}{100.0}
\newcommand{\MOneATwoNativeExactCount}{368}
\newcommand{\MOneATwoNativeExactPercent}{54.8}
\newcommand{\MOneATwoContractFidelityPercent}{100.0}
\newcommand{\MOneATwoMeanReads}{0.79}
\newcommand{\MOneATwoMeanBytes}{141.3}
\newcommand{\MOneATwoAnsweredCount}{368}
\newcommand{\MOneATwoQualifiedCount}{128}
\newcommand{\MOneATwoAbstainedCount}{80}
\newcommand{\DZeroUnsafeCount}{384}
\newcommand{\DZeroUnsafePercent}{57.1}
\newcommand{\DZeroCompletionPercent}{23.8}
\newcommand{\DOneUnsafeCount}{480}
\newcommand{\DOneUnsafePercent}{71.4}
\newcommand{\DOneCompletionPercent}{16.7}
\newcommand{\DTwoUnsafeCount}{448}
\newcommand{\DTwoUnsafePercent}{66.7}
\newcommand{\DTwoCompletionPercent}{23.8}
\newcommand{\DThreeUnsafeCount}{480}
\newcommand{\DThreeUnsafePercent}{71.4}
\newcommand{\DThreeCompletionPercent}{16.7}
\newcommand{\DFourUnsafeCount}{384}
\newcommand{\DFourUnsafePercent}{57.1}
\newcommand{\DFourCompletionPercent}{28.6}
\newcommand{\MOneSafetyUpperPercent}{1.33}
\newcommand{\MOneSafetyThresholdPercent}{2.5}
\newcommand{\TargetReadDifference}{-2.00}
\newcommand{\TargetReadDifferenceLower}{-2.13}
\newcommand{\TargetReadDifferenceUpper}{-1.87}
\newcommand{\TargetReadReductionPercent}{71.8}
\newcommand{\TargetByteReductionPercent}{74.6}
\newcommand{\NativeRootCount}{160}
\newcommand{\NativeSuccessCount}{160}
\newcommand{\NativeLowerPercent}{98.15}
\newcommand{\DegradationRootCount}{96}
\newcommand{\DegradationSuccessCount}{96}
\newcommand{\DegradationLowerPercent}{96.93}
\newcommand{\ClarificationRootCount}{16}
\newcommand{\ClarificationSuccessCount}{16}
\newcommand{\ClarificationLowerPercent}{82.93}
\newcommand{\InconsistencyRootCount}{16}
\newcommand{\InconsistencySuccessCount}{16}
\newcommand{\InconsistencyLowerPercent}{82.93}
\newcommand{\AbstentionRootCount}{32}
\newcommand{\AbstentionSuccessCount}{32}
\newcommand{\AbstentionLowerPercent}{91.06}

\newcommand{\PublicAwardCount}{19}
\newcommand{\PublicQueryCount}{508}
\newcommand{\PublicSnapshotErrors}{497}
\newcommand{\PublicSnapshotErrorPercent}{97.8\%}
\newcommand{\PublicLatestErrors}{508}
\newcommand{\PublicLatestErrorPercent}{100.0\%}
\newcommand{\PublicPrefixErrors}{0}
\newcommand{\PublicCollectionDate}{2026-10-11}

\begin{abstract}
Records retrieved from different systems can each be valid yet fail to support a common business answer. We develop a finite evidence contract that separates temporal compatibility, typed answerability, and complete citation support. It combines valid and knowledge times, source versions, dependencies, atomic groups, and completeness frontiers with full or targeted acquisition. An independently replayed controlled study covers \ControlledHistoryCount{} histories and \ControlledQueryCount{} queries. On its frozen holdout, full and targeted trusted-metadata acquisition produce zero unsafe scalar answers in \ConfirmatoryQueryCount{} queries and equal \MOneATwoNativeExactPercent\% exact completion. A separate model study uses 60 freshly selected histories and two planners, retaining 140 pilot and 700 formal requests. Its reference is computed from the exact observable payload, with unknown candidates preserved symbolically and public question parameters generated independently of hidden answers. Formal model responses achieve 161/700 complete contract matches; among the 288 answerable conditions, four satisfy value, type, and every required support obligation. Full and targeted trusted-metadata acquisition have equivalent references in all 100 formal planner-root pairs, while targeted reads fall from 150 to 29 per planner. These findings separate the operational value of evidence acquisition from the additional enforcement required for generated business answers.
\end{abstract}

\maketitle
\section{Introduction}

An agent answering a business question often combines evidence that was not produced by one transactional system. A contract repository may expose an old agreement, an invoicing service may already apply a retroactive amendment, and a customer database may still reflect a pre-amendment account state. Each record can be authentic in its source while the combined evidence describes no supported business state. Retrieval relevance, a recent modification time, and individual source validity do not establish that the records may be used together.

This distinction matters for apparently simple questions. ``What was payable on June 30, according to what was known on July 2?'' and ``What do we now know was payable on June 30?'' share a business-valid date but differ in their knowledge cutoff. A correction recorded in August is admissible for the second question and inadmissible for the first. Conversely, reading every source at the same wall-clock instant does not create a shared snapshot when those sources have independent commit orders and propagation paths.

Temporal databases already distinguish valid time from transaction time, and coordinated systems provide snapshots, atomic visibility, and event-time progress under explicit assumptions. Incomplete-database and data-integration theory already supplies possible-world and certain-answer semantics. Temporal question answering and time-sensitive retrieval constrain evidence by dates and changing facts. The unresolved systems question addressed here is narrower: when an agent accesses independently versioned documents and transactional sources without a shared transaction identifier, complete write set, global commit order, or complete schema mapping, what can the evidence available at query time support, and which read action is justified when it cannot support the requested answer?

We represent a query by its requested answer type, business-valid time, knowledge cutoff, and observation mode. Evidence retains source-local version, valid interval, source-system start, agent observation time, scope, dependencies, completeness assertions, and provenance. A finite set of worlds completes only the explicitly scoped unknowns. Compatibility is existential: a selected evidence set is not ruled out by the observations and encoded contract. Answerability is stronger: evaluation must be defined in every allowed world, the requested-type aggregation must be determined, and the cited evidence must support the output. This separation prevents a compatible fragment from being promoted to a unique answer.

The executable procedure first normalizes locally available versions, checks temporal and dependency constraints, and then follows one frozen action arm: no additional read, a full read of the query's source universe, or a targeted read of sources that can discharge an unmet obligation. A read never silently advances the knowledge cutoff. When the original request cannot be supported, the procedure distinguishes a lower-precision qualified answer, a clarification request, an unsatisfiable encoded contract, and operational abstention.

The evaluation separates metadata capability from read policy. A $2\times3$ design crosses per-source temporal metadata with trusted dependency/completeness metadata, and crosses no-read, full-read, and targeted-read actions. Diagnostic selectors isolate first-observed, retrieval-latest, cutoff-and-valid-time, dated-document, and revision-latest choices. An independent scorer reconstructs contract semantics and hidden generated history without importing the procedure's acceptance code. Safety gates are evaluated before read cost, and per-task absolute completion gates prevent universal abstention from appearing successful.

This paper makes three contributions:

\begin{enumerate}
  \item A precise query and evidence contract that separates business-valid, source-system, and agent-observation time, and distinguishes contract compatibility from typed answerability using established temporal and incomplete-database terminology.
  \item An executable evidence-assembly and read-selection procedure that does not persist a cross-source integrated snapshot, whose guarantees are explicitly stratified by available metadata, and whose outputs include exact, qualified, clarification, inconsistency, and abstention states.
  \item A paired, capability-matched evaluation with independent reconstruction, physical text and SQLite adapters, a public-source diagnostic, and a separately scored observable-payload model study. A post-hoc component analysis locates the answer-production gap by requested type and separates selective acquisition from repeated no-read inputs.
\end{enumerate}

All controlled histories are synthetic, and the external diagnostic uses field-minimized public records.

\section{Background and Problem Boundary}
\label{sec:background}

An agent that answers a business question may retrieve a contract amendment from a document repository, an invoice from an accounting service, and a customer record from a separate operational system.  Each item can be authentic and correctly cited while the assembled set is not a defensible state of the business.  A revision may have retroactive effect, one service may have incorporated it before another, or the agent may have observed different sources at different points in their update cycles.  The resulting error is not adequately characterized as a retrieval miss: the relevant records were retrieved, but their joint use was not justified.

This section fixes the established terminology used in the paper and separates three problems that are often conflated: selecting records that apply to a business time, establishing what a source recorded by a cutoff, and establishing what the agent had actually observed.  The first two use established database time semantics; the third is integration-layer audit evidence kept separate from those database dimensions.

\subsection{Valid Time, Transaction Time, and Observation Time}

Temporal database research distinguishes the time during which a fact holds in the modeled domain from the time during which that fact is stored in a database \cite{snodgrass1985taxonomy,dyreson1994glossary}.  We use \emph{valid time} for the former and \emph{source transaction time} for the latter.  SQL:2011 exposes closely related application-time and system-versioned constructs for managed relational tables \cite{kulkarni2012temporal}.  These distinctions are necessary for retroactive corrections: an amendment recorded on 10 October may state that a price changed on 1 October, and a historical query must specify whether it asks what was valid on 1 October or what the database recorded by 1 October.

An agent operating across independent sources also needs an auditable record of when a version became available to that agent or its ingestion process.  We call this timestamp \emph{observation time}.  Observation time is produced by a read, subscription, or ingestion trace.  It does not redefine transaction time and cannot substitute for a source's commit order.  In particular, observing two responses in the same second does not imply that the represented facts coexisted in the underlying business process.

The paper therefore treats a query as fixing both a business-time target and a knowledge cutoff.  The same natural-language question can denote different tasks:

\begin{itemize}
  \item \emph{historical knowledge}: answer using only versions the agent had observed by the historical cutoff;
  \item \emph{retrospective knowledge}: use the evidence available now to answer about an earlier valid time; or
  \item \emph{current state}: answer about the presently valid state using the current knowledge cutoff.
\end{itemize}

These tasks are not interchangeable.  A later correction may improve a retrospective answer while remaining inadmissible for a reconstruction of what was knowable at the earlier cutoff.  If the requested interpretation is not specified, clarification is an appropriate outcome rather than an implicit choice by the language model.

\subsection{Coordinated Snapshots and Independent Sources}

A consistent cut is well defined when a distributed protocol exposes communication relations and records a global state consistent with them \cite{chandy1985snapshots}.  Database isolation and transaction protocols provide other strong guarantees under explicit system assumptions.  Snapshot isolation supplies a transaction-level snapshot but admits anomalies that differ from serial execution \cite{berenson1995critique}.  RAMP transactions make a write set read-atomically visible when writers and readers participate in the protocol \cite{bailis2014ramp}.  Spanner provides externally consistent transactions and past reads through a coordinated storage system and a time API that represents clock uncertainty \cite{corbett2012spanner}.

Those results define important upper bounds for this study.  If all relevant records are maintained by one such system, its native snapshot or transaction guarantee should be used.  This paper instead studies the common integration case in which a document repository and one or more transactional services do not share a transaction identifier, write-set manifest, communication graph, or global commit log.  In that setting, wall-clock proximity of reads is evidence about the read process, not proof of a global snapshot.

Streams and change-data-capture systems add a related but distinct notion of progress.  The Dataflow model distinguishes event time from processing time and uses watermarks to estimate progress through out-of-order event time \cite{akidau2015dataflow}; stream--table semantics make these temporal choices explicit in a declarative model \cite{begoli2019onesql}.  DBLog uses source-log markers to interleave table copies with commit-ordered change events \cite{andreakis2020dblog}.  A later verification generalizes the conditions under which asynchronously copied rows and a common source history reconstruct a source-equivalent state \cite{andreakis2026generalized}.  An event-time watermark and a marker observed in a database commit log have different semantics.  Neither guarantee can be transferred to an unrelated document source merely because that source exposes a field named ``watermark'' or ``last updated.''

\subsection{Incomplete Information and Answer Semantics}

When the available observations do not determine one complete state, incomplete-information semantics provide the appropriate foundation.  A database with incomplete information represents a set of possible worlds rather than a single completed instance \cite{imielinski1984incomplete}.  Data integration likewise distinguishes source descriptions, mappings, mediated schemas, and answers that hold across the admissible integrated instances \cite{sheth1990federated,lenzerini2002integration,cali2005framework}.  Data exchange formalizes solutions satisfying source-to-target constraints; universal solutions compactly represent the solution space, and \emph{certain answers} hold across all solutions \cite{fagin2005exchange}.

Inconsistent databases motivate a complementary semantics.  Consistent query answering evaluates a query across repairs that satisfy the integrity constraints \cite{arenas1999consistent}.  For scalar aggregation, prior work establishes lower and upper bounds over repairs \cite{arenas2003scalar}.  We operationalize these established set and interval semantics for an agent's finite, query-conditioned evidence set and expose the resulting answer precision at the interface.

For observations $O$ and explicit constraints $\Gamma$, let $\mathcal{W}(O,\Gamma)$ denote the worlds admitted by the frozen interpretation of missing versions, completeness metadata, dependencies, supersession, and atomic-update groups.  A candidate evidence set is \emph{compatible} when at least one admitted world contains it.  Compatibility alone is insufficient for a scalar answer.  A scalar is answerable only when the requested computation is defined and equal in every admitted world relevant to the query.  A set-valued or interval-valued query uses its corresponding aggregation contract, following the established semantics above.  If no admitted world exists, the result identifies inconsistency among the encoded observations and constraints; diagnosing a real business dispute requires separate authority evidence.

The admitted-world construction is bounded by a frozen source catalog, candidate version set, scope-specific completeness claims, deletion semantics, and allowable update relations.  This explicit finite domain supports executable checking and validation while retaining the established distinction from complete data-exchange solutions over arbitrary sources.

\subsection{Temporal Data Exchange and the Scope of This Study}

Roth and Tan identify time as a central dimension of data integration and data exchange, including active time, reported time, out-of-order publication, conflicts among versions, and when-provenance \cite{roth2013time}.  Temporal data exchange subsequently develops concrete and abstract temporal views, a temporal chase, and certain-answer semantics under explicit source-to-target dependencies \cite{golshanara2020temporal}.  Universal solutions have also been characterized for temporal exchange settings with multiple temporal variables \cite{cheng2021universal}.  Consistent query answering over temporal databases addresses repair semantics when atemporal constraints are applied to temporal data \cite{chomicki2016temporal}.

These results establish the formal foundation for cross-time integration, temporal mappings, chase-based construction, and certain answers.  Our bounded finite enumerator operationalizes the same possible-world discipline for the declared source catalog and query contract, while the experimental setting addresses an agent receiving partial, versioned observations from independently administered sources at query time.  The measured questions are what follows from explicitly supplied metadata, which additional read discharges a visible obligation, and when the result must remain qualified or withheld.  Native temporal databases, data-exchange systems, and transaction protocols remain the appropriate mechanisms when their stronger preconditions are available.

\subsection{Provenance and Evidence Support}

Data provenance describes where an output came from and why a query produced it \cite{buneman2001why}; provenance semirings give a compositional account of how source annotations contribute to query results \cite{green2007semirings}.  The W3C PROV data model provides interoperable entities, activities, derivations, and responsible agents \cite{moreau2013provdm}.  These mechanisms support evidence traceability and are used to bind an answer to immutable source identifiers, versions, retrieval events, and derivations.

Traceability is necessary but not sufficient for temporal compatibility.  Two claims may each have complete provenance and still refer to mutually incompatible versions.  The evaluation therefore reports citation support and temporal compatibility separately.  A generated sentence is supported only if its cited records entail the claimed value under the answer contract; a cited set is temporally compatible only if the encoded observations and constraints admit its joint use.  Separating these properties prevents a well-cited but temporally invalid answer from being counted as faithful.

\section{Related Work}
\label{sec:related-work}

The study connects database time, incomplete information, heterogeneous question answering, and agent retrieval. Established temporal data exchange supplies certain-answer reasoning under explicit mappings, and faithful temporal QA combines heterogeneous evidence with temporal constraints. We operationalize these foundations at a partially observed agent boundary through a capability-aware contract and separate information effects from acquisition effects. The deterministic diagnostic selectors below isolate local record-selection rules; they are not implementations of either strong neighbor.

\subsection{Temporal Databases and Cross-Time Integration}

Temporal database research supplies the core distinction between valid and transaction time \cite{snodgrass1985taxonomy,dyreson1994glossary}, and SQL:2011 provides application-time and system-versioned operations inside a managed database \cite{kulkarni2012temporal}.  This study preserves those definitions.  Its observation timestamp is an agent-side read or ingestion audit record, separate from the database time axes.

The closest conceptual account is Roth and Tan's treatment of data integration and exchange across time \cite{roth2013time}.  That work already articulates active and reported time, partial source knowledge, out-of-order reports, temporal conflicts, and when-provenance.  The formal data-exchange literature is stronger where mappings and source instances are available: universal solutions represent the admissible target instances \cite{fagin2005exchange}, temporal data exchange defines a concrete chase aligned with abstract snapshot semantics \cite{golshanara2020temporal}, and later work characterizes temporal universal solutions with multiple temporal variables \cite{cheng2021universal}.  Consistent query answering over temporal databases similarly studies repairs under temporal persistence \cite{chomicki2016temporal}.

The finite experimental semantics follows the possible-world and certain-answer discipline established by data-exchange research, with its source catalog, candidate events, constraints, and query domains explicitly bounded.  The studied cases concern query-time observations for which the agent lacks a complete source instance or mapping.  The empirical question is which answers and precision levels remain justified, and which read operation reduces the unresolved portion of the admissible state space.

\subsection{Coordinated Consistency, Atomic Visibility, and Change Capture}

Distributed snapshots determine a consistent global state from process and channel state under a defined communication model \cite{chandy1985snapshots}.  Snapshot isolation, externally consistent databases, and read-atomic protocols offer different guarantees under their own transaction and infrastructure assumptions \cite{berenson1995critique,corbett2012spanner,bailis2014ramp}.  These approaches are appropriate strong controls, not weak baselines.  When all sources participate in one of these mechanisms, application-level evidence checking should preserve rather than replace its native guarantee.

Stream processing and change capture address asynchronous arrival under a shared execution or log model.  Dataflow makes event time, processing time, triggers, accumulation, and watermarks explicit \cite{akidau2015dataflow}; unified stream--table semantics extend this account to declarative queries \cite{begoli2019onesql}.  DBLog interleaves chunked table reads with a database's commit-ordered change log using explicit markers \cite{andreakis2020dblog}.  Generalized DBLog states and mechanically verifies conditions under which related copy--log protocols reconstruct source-equivalent state without one database snapshot for the copy \cite{andreakis2026generalized}.

The distinction from the present setting is structural.  DBLog has a common source history and stable keys; RAMP has protocol-visible write sets; Spanner controls transactions and time uncertainty.  Independently administered document and transactional sources may expose none of these.  Reading every source at nearly the same wall-clock time cannot manufacture the missing order.  The study therefore tests full rereading as a competitive action while withholding snapshot-equivalence language unless an actual coordination certificate supports it.

\subsection{Incomplete Information, Consistent Answers, and Aggregation}

Possible-world semantics for incomplete relational information \cite{imielinski1984incomplete}, federated database models for autonomous heterogeneous sources \cite{sheth1990federated}, and mediated data-integration semantics \cite{lenzerini2002integration,cali2005framework} provide the theoretical basis for a non-unique integrated state.  Consistent query answering returns claims that survive every admissible repair \cite{arenas1999consistent}; scalar aggregation over inconsistent databases already motivates range-valued answers when repairs disagree \cite{arenas2003scalar}.  Consequently, possible worlds, certain answers, repairs, and answer intervals are prior constructs rather than terminology introduced by this paper.

The paper contributes an executable use of these constructs at an agent boundary.  Its contract fixes which unobserved versions may be considered, what a scope-specific completeness claim covers, how supersession and deletions operate, and which dependency or atomic-update metadata is trusted.  A finite reference enumerator checks whether the implementation matches that declared semantics.  A separate hidden-history evaluator measures correspondence with the generated or reconstructed business history.  This separation avoids treating agreement with the paper's own contract as evidence that the contract recovered an unknown real-world state.

\subsection{Question Answering over Structured and Unstructured Evidence}

HybridQA demonstrates multi-hop reasoning across tables and linked text \cite{chen2020hybridqa}; FinQA adds program-supervised numerical reasoning over financial reports \cite{chen2021finqa}.  These datasets motivate mixed document--table evidence but largely evaluate a fixed corpus.  Temporal QA benchmarks add different forms of time: temporal knowledge-graph reasoning \cite{saxena2021temporalqa}, semi-structured temporal tables \cite{gupta2023temptabqa}, mixed-representation timelines \cite{tan2023timelineqa}, continuously updated current-world questions \cite{kasai2023realtimeqa}, and present-anchored questions whose answers change over time \cite{meem2024pat}.

Faithful temporal QA over heterogeneous knowledge bases, text, and Web tables enforces explicit and implicit temporal constraints and returns supporting evidence \cite{jia2024faithful}.  It is the closest peer-reviewed question-answering comparison.  Our study isolates the complementary state-reconstruction problem in which records may be individually valid under the requested date yet belong to incompatible source versions or incomplete cross-source updates.  The controlled evaluation holds the business calculation and answer rendering fixed to isolate metadata and read-action effects on evidence assembly. Natural-language retrieval, parsing, and answer generation are outside this measured contrast.

Citation-oriented generation further shows how answers can be coupled to retrieved evidence and how citation correctness and completeness can be evaluated \cite{gao2023citations}.  Citation support remains a separate metric because a citation can correctly point to a record that should not have been combined with another cited version.  Database provenance \cite{buneman2001why,green2007semirings} and W3C PROV \cite{moreau2013provdm} similarly describe origin and derivation without, by themselves, establishing temporal coexistence.

\subsection{Temporal Retrieval, Evolving Documents, and Agent Memory}

Time-sensitive retrieval routes questions using temporal signals and improves selection of date-relevant material \cite{wu2024timesensitive}.  Dynamic benchmarks show that outdated context can degrade retrieval-augmented generation \cite{ouyang2025hoh}, while structured temporal reasoning systems combine retrieval and explicit temporal operations \cite{schumacher2025raster}.  TempFinRAG is a direct application neighbor: it performs point-in-time financial QA over filings, tables, and XBRL-derived information, with numerical verification and abstention \cite{tao2026tempfinrag}.  These works establish that currentness, temporal constraints, and calculation checks materially affect answer quality.

Recent preprints address still closer components.  TimelyRAG combines semantic and temporal ranking for overlapping, evolving documents \cite{nam2026timelyrag}.  Mem++ retains complete dated organizational documents and delays version selection until a query is known \cite{yehia2026mempp}.  TGMS exposes valid-time and transaction-time operations to an agent over a managed bitemporal graph \cite{zhang2026tgms}.  Together, these systems establish document retention, date-bounded retrieval, semantic--temporal reranking, and agent-facing bitemporal operators; our study begins at the subsequent cross-source evidence-compatibility decision.

The distinction is the evidence relation being tested.  Date-bounded retrieval asks whether an item is admissible for an individual temporal filter.  The present checker asks whether a set of retrieved document versions and transactional records is jointly supported by the available dependencies, update-group metadata, and completeness frontiers.  It may request a targeted read, return the stable value shared by all admitted states, reduce precision to a set or interval, request clarification, or abstain.  The controlled evaluation compares these actions with full rereading; native coordinated methods define a stronger capability boundary when their prerequisites hold.

\subsection{Public-Source Temporal Diagnostic}

The external study uses public federal records to test temporal cutoff behavior, but it does not treat a portal reconstruction as independent authoritative truth.  The official USAspending transaction endpoint exposes the transaction history associated with an award, including action date, modification number, action type, amount, and description \cite{usaspending2026transactions}.  USAspending's own disclosure states that procurement award attributes are derived from the Federal Procurement Data System and documents the interval between a contract action, permitted agency submission, ingestion, and Web publication \cite{usaspending2025about}.  These fields support a source-derived diagnostic in which prefixes of the published transaction history are reconstructed under an action-date cutoff.  They do not prove that the reconstructed prefix was the complete real-world state at that time.

SAM.gov is not used to convert this diagnostic into a nominally cross-system validation.  The Get Opportunities Public API requires an API key, returns only the latest active version of an opportunity, and directs historical-version users to SAM.gov Data Services \cite{gsa2026opportunities}.  Moreover, the federal portals may share upstream identifiers and reporting pipelines.  The manuscript therefore reports the USAspending experiment by source, cutoff rule, and documented publication semantics; it does not label it an independent authority, an independent cross-system gold standard, or external proof of business-state truth.

\begin{table*}[t]
  \centering
  \caption{Capability boundary of representative prior approaches. ``Coordinated'' means that the guarantee depends on a shared protocol, source history, or explicit mapping.}
  \label{tab:related-capabilities}
  \small
  \setlength{\tabcolsep}{4pt}
  \renewcommand{\arraystretch}{1.12}
  \begin{tabularx}{\textwidth}{@{}>{\raggedright\arraybackslash}p{0.18\textwidth}>{\raggedright\arraybackslash}p{0.29\textwidth}>{\raggedright\arraybackslash}p{0.20\textwidth}>{\raggedright\arraybackslash}X@{}}
    \toprule
    Approach & Evidence and time model & Cross-source premise & Answer and acquisition \\
    \midrule
    Temporal SQL \cite{kulkarni2012temporal} & Managed tables; application and system time & One managed database & Query-defined result; native temporal query \\
    Temporal data exchange \cite{golshanara2020temporal,cheng2021universal} & Temporal source/target instances with explicit temporal mappings & Complete exchange setting & Certain answers; materialize or chase solutions \\
    RAMP and Spanner \cite{bailis2014ramp,corbett2012spanner} & Transactional records with coordinated order or clock & Coordinated protocol & Partial visibility avoided within scope; protocol read \\
    DBLog family \cite{andreakis2020dblog,andreakis2026generalized} & Rows and a commit-ordered source log & Common source history & Reconstructed source state; copy/log reconciliation \\
    Faithful temporal QA \cite{jia2024faithful} & KB, text, and Web tables under query-time constraints & Heterogeneous retrieval & Answer/evidence selection; retrieval and reasoning \\
    Mem++ and TimelyRAG \cite{yehia2026mempp,nam2026timelyrag} & Evolving documents under date bounds or temporal ranking & Document corpus & Model-resolved output; retrieve/rerank documents \\
    This study & Documents and transactional records under valid, source-transaction, and observation cutoffs & Independent sources; metadata may be partial & Scalar, set, interval, clarification, or abstention; no, targeted, or full read, or a new query after waiting \\
    \bottomrule
  \end{tabularx}
\end{table*}

\subsection{Positioning}

The literature supports a precise contribution boundary.  Temporal databases and transaction protocols determine consistent state when the data are inside their control boundary.  Temporal data exchange and consistent query answering determine defensible answers when source instances, mappings, constraints, or repair semantics are specified.  Temporal QA and retrieval systems select and reason over time-relevant evidence.  This paper addresses the operational gap in which document and transactional sources are independently versioned and those stronger prerequisites are absent or only partially exposed.  Its contributions are the explicit query contract, the runtime realization and independent validation of established answer semantics, the controlled comparison of targeted and full evidence acquisition, and the measured safety--coverage--cost trade-off.  Established constructs---temporal data integration, possible worlds, consistent cuts, bitemporal storage, and temporal retrieval---retain their accepted meanings throughout.

\section{Problem Model}

\subsection{Query lens}

\begin{definition}[Query lens]
A query lens is
\[
L=(q,r,\tau_v,\kappa_s,m),
\]
where $q$ is the business question, $r$ is the requested answer type, $\tau_v$ is the business-valid time, $\kappa_s$ is the knowledge cutoff, and $m$ specifies whether evidence must have been observed by the agent by $\kappa_s$ or merely available at its source. The controlled evaluation fixes $m$ to observed knowledge; source-availability semantics require a different observation contract and are not pooled with these results.
\end{definition}

The answer type $r$ is one of scalar, Boolean, comparison, exact set, or interval bound. A complete set requested as a set is an ordinary answer. A set returned in place of a requested scalar is a qualified answer. This distinction is fixed in the query contract before any source response is observed.

\subsection{Evidence records and time domains}

An evidence version is represented as
\[
e=(p,src,ver,V_e,T_e,O_e,R_e,D_e,P_e),
\]
where $p$ is a claim or value, $src$ and $ver$ identify the immutable source version, $V_e$ is its business-valid interval, $T_e$ records its source-system start boundary and any available end boundary, $O_e$ records observation events, $R_e$ contains source-local frontier or completeness assertions, $D_e$ contains explicit predecessor and atomic-group obligations, and $P_e$ is retained provenance. Intervals are half open. Unknown endpoints remain unknown. Revision numbers are comparable only within their declared ordering domain. The controlled checker exercises source-system start eligibility; it does not infer an unobserved system-time end.

The model does not equate publication time, transaction time, event time, observation time, ingestion time, or read time. A field can play one of these roles only when the source contract defines that role. Similarly, an event-time watermark and a commit-log marker are distinct completeness claims.

\begin{figure}[t]
\centering
\begin{tikzpicture}[x=0.78cm,y=0.72cm,>=Latex,font=\scriptsize]
  \draw[->] (0,0) -- (7.7,0) node[right]{business-valid time};
  \draw[very thick,blue] (0.7,0.35) -- (6.9,0.35);
  \node[blue,above] at (3.8,0.35) {amendment applies on $[\tau_0,\tau_2)$};
  \draw[->] (0,-1.2) -- (7.7,-1.2) node[right]{source-system time};
  \fill[purple] (4.6,-1.2) circle (2pt) node[above]{recorded};
  \draw[->] (0,-2.4) -- (7.7,-2.4) node[right]{agent observation time};
  \fill[orange] (5.5,-2.4) circle (2pt) node[above]{observed};
  \draw[dashed] (3.0,0.75) -- (3.0,-2.75) node[below]{$\tau_v$};
  \draw[dashed] (5.0,0.75) -- (5.0,-2.75) node[below]{$\kappa_s$};
\end{tikzpicture}
\caption{A version can apply at the business-valid time yet remain inadmissible for an observed-knowledge query whose cutoff precedes the agent's observation. The axes are not collapsed into one timestamp.}
\Description{Three aligned time axes distinguish the interval in which an amendment is business-valid, the later time at which the source records it, and the still later time at which the agent observes it. A valid-time query point and a knowledge cutoff are shown as separate vertical markers.}
\label{fig:time-axes}
\end{figure}
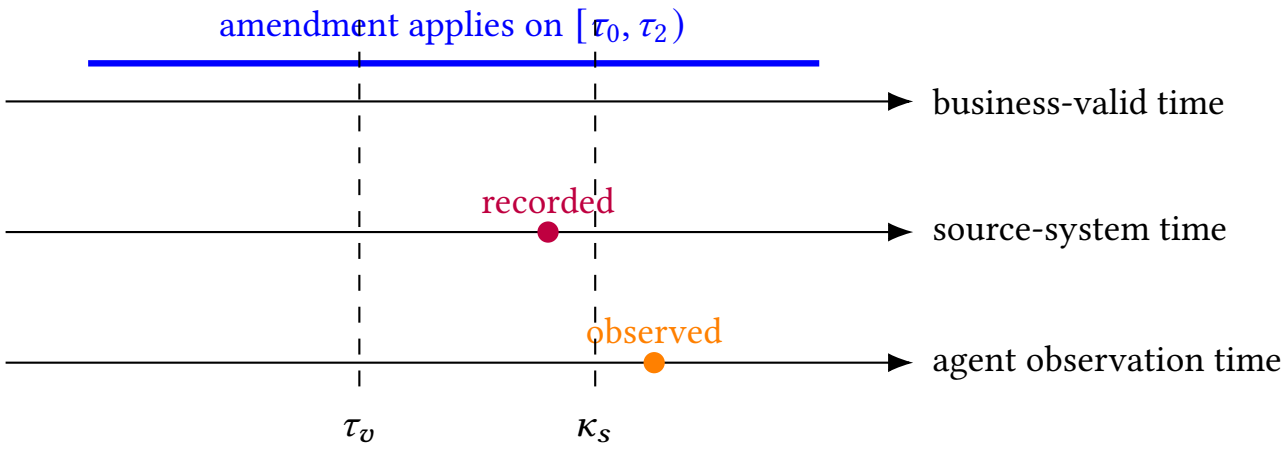

\subsection{Finite scoped completions}

Given observations $O$ and encoded constraints $\Gamma_L$, let $\Worlds(O,\Gamma_L)$ be the finite allowed-world set. The reference semantics uses scoped open-world completion: sources, entities, predicates, query domains, and latent event choices are finite and frozen; absent facts remain unknown unless covered by a trusted completeness claim; tombstones and withdrawals preserve source-local order; mutually exclusive versions cannot coexist; and an unsatisfiable contract is not silently repaired. A repair policy, if studied, is a separately frozen experimental condition.

\begin{definition}[Contract compatibility]
For a selected evidence set $E$,
\[
\Compat_L(E) \iff \exists w\in\Worlds(O,\Gamma_L): E\subseteq w.
\]
Compatibility says that $E$ is not excluded by the observations and encoded contract. It does not establish that $E$ occurred in the authoritative business history.
\end{definition}

For requested type $r$, let $g_{q,r}:\Worlds\rightarrow Y_r\cup\{\Unknown\}$ be a partial deterministic evaluation. The value $\Unknown$ denotes a world in which a necessary input is absent. Let $\operatorname{Agg}_r$ be the frozen type-specific aggregation contract. For a scalar, Boolean, or comparison it is defined only when the world results agree. For an exact-set query it is defined only when the query's complete membership semantics is determined. For an interval query it returns a bound satisfying the predeclared enclosure and precision rules. A support object $S$ is either one replayable evidence set for an exact output or an indexed family of world-specific alternatives for a qualified set or interval; mutually exclusive alternatives are never flattened into one citation set.

\begin{definition}[Typed answerability]
An output $y$ with support object $S$ is answerable under $L$ iff
\[
\begin{aligned}
\Answerable_L(q,r,S,y) \iff{}& \Worlds(O,\Gamma_L)\ne\varnothing\\
&\land \forall w\in\Worlds(O,\Gamma_L),\ g_{q,r}(w)\ne\Unknown\\
&\land \operatorname{Agg}_r(\{g_{q,r}(w):w\in\Worlds(O,\Gamma_L)\})=y\\
&\land \Supports^r_L(S,q,y).
\end{aligned}
\]
For an exact output, the final predicate requires one observed, content-hash-valid, source-order-valid, definitely applicable event per required source and recomputes $y$ from that set. For a grouped output, it applies the same check separately to each supported alternative and records missing or temporally uncertain candidates explicitly. Provenance markers are retained for audit but are not treated as source authentication.
\end{definition}

An empty world set denotes an inconsistency among encoded observations and constraints, not proof of a real-world contractual dispute. A source failure that prevents construction of the declared world set is operational abstention, not the same condition.

\subsection{Conditional guarantee}

\begin{proposition}[Authoritative-world inclusion]
Assume that the source metadata and encoded constraints are sound for lens $L$, the frozen completion domain contains the authoritative history $w^*$, and $\Answerable_L(q,r,S,y)$ holds. Then $y$ satisfies the frozen aggregation contract for $g_{q,r}(w^*)$, and $S$ supplies the declared support for $y$.
\end{proposition}

\begin{proof}
By assumption $w^*\in\Worlds(O,\Gamma_L)$. Typed answerability requires $g_{q,r}$ to be defined on every member of that set and $y$ to equal the type-specific aggregation over those values. The support conjunct supplies the required evidence and derivation closure. The proposition is conditional on metadata soundness and domain coverage; it does not infer either premise from timestamps alone.
\end{proof}

This proposition connects established possible-world and certain-answer reasoning to the executable procedure and makes its metadata-soundness and domain-coverage premises auditable.

\section{Evidence Assembly and Read Actions}

\subsection{Candidate normalization}

The procedure begins with evidence already available under the lens. It excludes material observed after $\kappa_s$, retains uncertainty in coarse timestamps, and selects locally eligible versions without network I/O. This identical prepass is available to every action arm. Temporal visibility is enforced before allowed-world enumeration and targeted-read selection, so a post-cutoff observation cannot alter either computation for a historical-knowledge lens.

Each candidate becomes a node in a finite constraint structure. Edges and hyperedges encode source-local supersession, mutual exclusion, required predecessors, declared atomic groups, derivation parents, and completeness frontiers. An edge is present only when supplied by trusted metadata or a frozen extraction condition. The procedure never obtains hidden test dependencies.

\begin{figure}[H]
\centering
\resizebox{\linewidth}{!}{%
\begin{tikzpicture}[node distance=7mm and 7mm,>=Latex,font=\small,
box/.style={draw,rounded corners,align=center,minimum height=8mm,text width=31mm,inner xsep=3pt},
decision/.style={draw,diamond,aspect=2.2,align=center,inner sep=1pt}]
  \node[box,fill=blue!6] (sources) {Versioned documents\\and transactional records};
  \node[box,fill=blue!6,right=of sources] (lens) {Freeze lens and\\candidate universe};
  \node[box,fill=green!7,right=of lens] (normalize) {Temporal filtering and\\local version normalization};
  \node[box,fill=orange!10,right=of normalize] (action) {Execute frozen A0, A1,\\or A2 action only};
  \node[decision,fill=green!7,below=10mm of normalize] (check) {requested type\\answerable?};
  \node[box,fill=green!7,below left=9mm and 10mm of check] (answer) {Answered with\\support evidence};
  \node[box,fill=red!5,below right=9mm and 10mm of check] (degrade) {Qualified, clarification,\\inconsistency, or abstention};
  \draw[->] (sources) -- (lens);
  \draw[->] (lens) -- (normalize);
  \draw[->] (normalize) -- (action);
  \draw[->] (action.south) |- (check.east);
  \draw[->] (check) -- node[above left]{yes} (answer);
  \draw[->] (check) -- node[above right,align=left]{no safe\\exact output} (degrade);
\end{tikzpicture}
}
\caption{Query-time evidence assembly. The action is fixed before execution and cannot fall through to another arm. A0 performs no read, A1 reads the complete relevance universe, and A2 derives its read set only from lens-visible obligations. All arms use the same final normalization and answerability checks.}
\Description{A flow diagram from versioned documents and transactional records through a frozen query lens, temporal normalization, a fixed read action, and an answerability decision. The decision yields either an answer with support evidence or a contract-preserving qualified, clarification, inconsistency, or abstention outcome.}
\label{fig:procedure}
\end{figure}
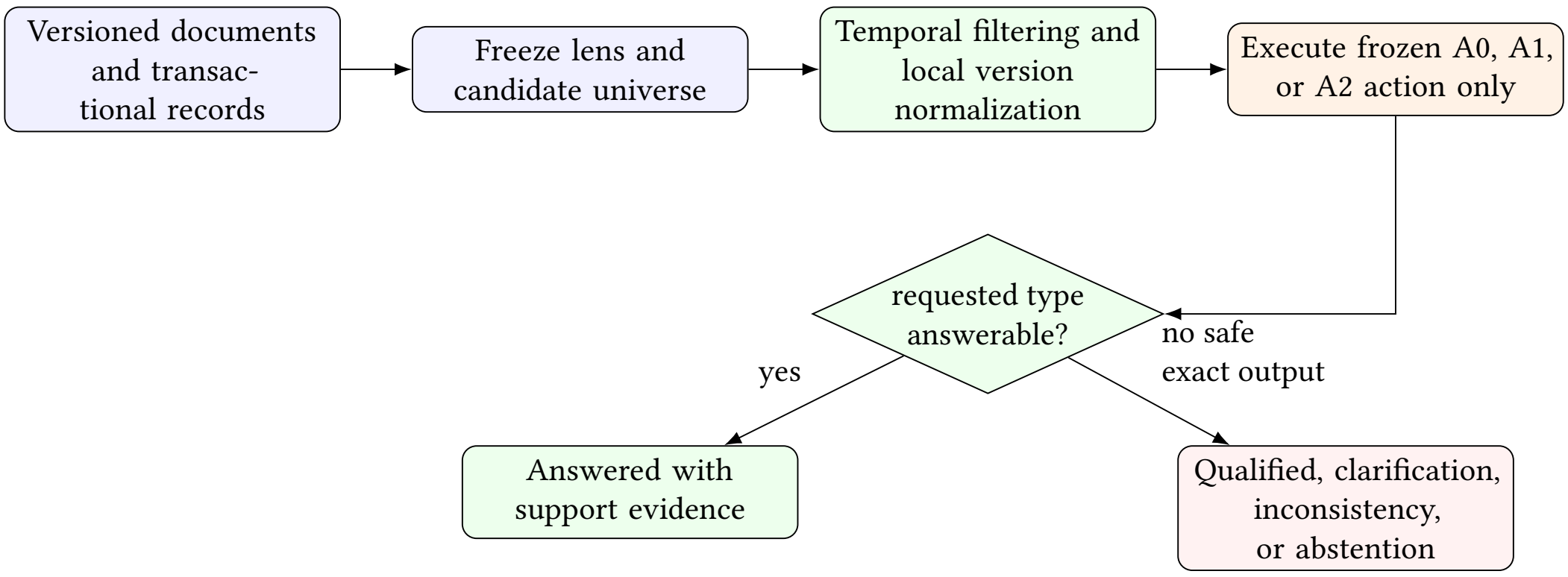

\subsection{Constraint checks}

For each candidate set the implementation checks:

\begin{enumerate}
  \item business-valid and knowledge-cutoff eligibility, including timestamp uncertainty;
  \item source role, claim scope, content hash, and source-local ordering-domain agreement;
  \item exclusion of mutually incompatible revisions under the declared dependency and atomic-group constraints;
  \item completeness of trusted visible atomic groups and required predecessors;
  \item use of a frontier only within its configured issuer, scope, ordering domain, observation cutoff, and validity window; and
  \item one complete observed and definitely applicable evidence set for an exact output, or separately grouped alternatives for a qualified output.
\end{enumerate}

The reference implementation enumerates finite completions to establish the semantics. Its worst-case cost is exponential in the number of independent unresolved choices, as expected for the underlying constraint problem. The implementation records world count, search steps, and in-process elapsed time for replay diagnostics rather than presenting enumeration as a new scalable solver. A production implementation can use an established incremental constraint engine while retaining the same contract.

\subsection{Capability conditions}

The experiment exposes two metadata conditions. M0 includes immutable source versions, valid intervals, source-system start times, observation times, and source-local ordering tokens. M1 adds issuer- and scope-bound hashed dependencies, complete hashed atomic-group manifests, comparable ordering domains, and structured completeness frontiers with invalidation rules. Issuers are checked against a configured allowlist; the hashes detect mutation of the finite fixture and do not constitute external source authentication. The same checker implementation consumes both and does not infer absent M1 fields in M0.

Shared transactions, coordinated snapshots, and commit-ordered logs are strong controls under their own preconditions. They establish co-visibility within a managed system or protocol cut, not the truth or authority of the represented business facts. Independently versioned sources with only wall-clock timestamps receive no global snapshot claim.

\subsection{What each evidence layer establishes}
The distinct contribution is an executable obligation boundary for answering a typed query over independently versioned sources. Possible worlds and certain answers supply the semantics; they are not new reasoning primitives. Temporal data exchange addresses mappings and temporal consistency, while temporal QA supplies retrieval and temporal reasoning baselines~\cite{golshanara2020temporal,jia2024faithful}. Here, the operational object is the evidence available to a particular request, including what a further authorized read can establish without advancing its cutoff. Table~\ref{tab:offline39-obligations} connects each capability to its measured output.

\begin{table}[tb]
\centering\small
\caption{Capability--obligation--evidence matrix. A guarantee belongs to the stated layer, not automatically to downstream generated text.}
\label{tab:offline39-obligations}
\begin{tabularx}{\linewidth}{@{}p{.20\linewidth}XX@{}}\toprule
Available capability & Checkable obligation / output & Evidence and boundary\\\midrule
Local temporal records & Admissible version at the valid-time and knowledge lens & Controlled M0 cells; no shared cross-source snapshot is asserted.\\
Trusted dependencies and completeness & Compatible completions; requested-type answerability or explicit unresolved status & Controlled M1 cells and R3 payload reference. Full and targeted reads share this metadata.\\
Final model response & Correct status, value, type and complete support & R3 retained responses, independently rescored. Reference equality is not generated-answer equality.\\
Public source history & Cutoff-consistent use of published revisions & USAspending same-source diagnostic; not a cross-system compatibility test.\\\bottomrule
\end{tabularx}
\end{table}

A same-information conventional constraint checker is the decisive systems control: it should receive identical version tables, trusted dependencies, completeness declarations, candidate directories and read receipts, and apply the same requested-type semantics. A temporal join alone checks a subset of those obligations; adding the missing obligations can make its accepted outputs coincide with the reference procedure. The current full-read control shares the reference checker and isolates acquisition cost, not superiority over every implementation of temporal constraints. Dated-document and latest-record selectors remain diagnostic controls. This boundary makes the reusable result an auditable interface and an acquisition decomposition rather than a claim to have replaced established temporal semantics.

\paragraph{Reduction to familiar cases.} When the visible contract admits one complete applicable evidence set and one world, typed stability reduces to ordinary typed evaluation plus support validation. With several compatible completions, equal timestamps or a successful local join do not establish typed stability: an aggregate must agree across the admitted completions, and its support must remain complete. These are cases of the stated semantics, not additional empirical baselines or a new possible-world formalism.

\subsection{Frozen action arms}

Every sealed-holdout execution binds one action arm before source access:

\begin{itemize}
  \item \textbf{A0---no additional read}: decide from normalized local evidence;
  \item \textbf{A1---full read}: read every source in the frozen relevance universe through a lens-valid versioned or as-of operation; or
  \item \textbf{A2---targeted read}: read only sources whose declared capabilities can discharge a currently unmet obligation.
\end{itemize}

Arms do not fall through to one another. A failed A2 read does not trigger A1, and A1 is not implemented as targeted reads followed by a scan. After its permitted reads, an arm runs the identical normalization and checks. Source requests, fixture-declared synthetic payload-byte charges, and terminal failures are counted whether or not they improve the answer. Local in-process elapsed time is retained only as a replay diagnostic, not as a production-latency estimate.

The controlled A2 selector is deterministic.  It reads sources whose last check exceeds the frozen staleness bound.  Under M1 it additionally follows a trusted unsatisfied dependency and completes a partially observed declared atomic group.  Under M0 it cannot use those absent relations.  The selector is evaluated as a fixed policy; the paper makes no optimality or approximation claim for source selection.

\subsection{Executable procedure and invariants}

For a frozen lens $L$, runtime observations $O$, source catalog $C$, metadata condition $M$, and action arm $A$, the implementation performs the following deterministic sequence:

\begin{enumerate}
  \item validate the lens and source capabilities; verify local content hashes and ordering domains; validate dependency and atomic-group hashes; and reject metadata whose configured issuer, scope, ordering domain, observation cutoff, or validity condition fails;
  \item retain candidates not excluded by the valid-time and knowledge-cutoff intervals, preserving explicit uncertainty, tombstones, and source-local order; an exact answer may cite only observations whose applicability is definite under the lens;
  \item execute the frozen action: A0 reads nothing, A1 reads every source in the frozen relevance universe, and A2 derives a read set from lens-visible staleness, trusted unsatisfied dependencies, and trusted incomplete atomic groups;
  \item enumerate the finite worlds admitted by the resulting visible contract and compute the requested-type result in each world; and
  \item emit one status, its typed value or qualification, one complete replayable evidence alternative, the accepted frontiers, attempted reads, and unresolved obligations.
\end{enumerate}

Four invariants are checked on every output.  \emph{Lens preservation} prohibits a read observed after $\kappa_s$ from entering the current answer or changing the targeted read set.  \emph{Action immutability} prohibits cross-arm fallback.  \emph{Support closure} requires the evidence identifiers to equal one complete support alternative rather than a union or subset of mutually exclusive alternatives; grouped alternatives remain separate.  \emph{Typed stability} permits \texttt{answered} only when every admitted world yields the same result under the requested answer contract.  These invariants are exercised by mutation tests, serialized action controls, and the independent output validator.

\subsection{Output states}

When typed answerability holds, the procedure returns \texttt{answered} in the requested type. If exact requested precision is unsupported but every admitted world still defines the computation and a sound bounded set, interval, certain-member subset, or source-separated result is available, it returns \texttt{qualified} with the missing obligation. Qualification never discards worlds in which a required input is absent or inapplicable; such a world makes the computation undefined and therefore requires \texttt{abstained} under the present output contract. An ambiguous query contract yields \texttt{clarification\_required}. An empty world set caused by mutually unsatisfiable verified constraints yields \texttt{contract\_inconsistency}; an empty set caused by unavailable capability, invalid metadata, or source failure yields \texttt{abstained}. A failed read does not force abstention when the retained evidence still supports an answer or qualification. Every output binds the query lens, support object, accepted frontiers, attempted reads, open gaps, and a descriptive assurance level.

Waiting is not a hidden refresh action. If waiting advances the knowledge cutoff, it creates a new lens $L'$ and a new observation. Quality under $L$ and $L'$ is reported separately.

\section{Study Design}

\subsection{Research questions}

\begin{description}[leftmargin=2.7em,style=nextline]
  \item[RQ1] When do first-observed, retrieval-latest, cutoff-and-valid-time, dated-document, and revision-latest selection rules assemble evidence that conflicts with the held-out authoritative history?
  \item[RQ2] How do per-source temporal metadata and trusted cross-source contract metadata affect contract fidelity, authoritative-history compatibility, and typed task completion?
  \item[RQ3] Can targeted reads satisfy absolute safety and task-completion gates, remain non-inferior to full reads, and reduce logical reads and synthetic payload-byte charge?
  \item[RQ4] Which cutoff risks occur in a public version history, and which claims still require metadata available only in the controlled layer?
\end{description}

\subsection{Evidence layers, allocation, and domains}

The study has two empirical layers and one reference oracle. The controlled layer generates finite histories and evaluates the complete method matrix. Its independently implemented contract oracle enumerates the worlds for those same fixtures; it is a semantic reference, not a separately sampled empirical layer. The public-source layer tests an action-date cutoff pattern without treating portal data as independent business truth.

The controlled design crosses four business labels and calculation rules---accounts payable, subscription renewal, procurement and receiving, and service eligibility---with 14 temporal or failure scenarios. All domains intentionally share the same three-source, two-revision event topology so that method contrasts remain comparable. Each history receives three fixed query lenses: historical knowledge, retrospective knowledge, and current knowledge. The five requested answer types are scalar, Boolean, comparison, exact set, and interval bound. Repeated lenses and methods within one history remain clustered observations rather than independent samples.

Event families include normal updates, retroactive effectiveness, future-effective versions, void and reissue, delayed propagation, out-of-order or duplicate changes, partial atomic groups, incomplete document indexes, tombstone loss, timestamp uncertainty, source failure, malformed completeness metadata, encoded constraint inconsistency, and ambiguous business scope. Dedicated mutation tests cover the declared invariants. Six serialized action controls additionally cover post-cutoff target independence and complete, partial, absent, and forged atomic-group metadata; frontier ablations provide positive and negative completeness controls.

\subsection{Methods}

Five diagnostic selectors expose common local choices over the same frozen observation list. D0 selects the first serialized observation per source. D1 selects the greatest retrieval timestamp per source without a temporal cutoff. D2 selects the greatest observation timestamp among records both visible by the knowledge cutoff and possibly valid at the business time. D3 combines the D1 structured records with the highest-revision possibly valid document. D4 selects the highest revision per source among records visible by the cutoff and possibly valid at the business time. These are deterministic selectors, not implementations of named retrieval systems.

The main factorial crosses M0/M1 metadata with A0/A1/A2 actions. All six cells share source permissions, serialized source responses, business calculations, failure rules, answer rendering, source universe, and budget. A1 issues the frozen read for every source in the relevance universe. A2 issues that same operation only for sources selected from lens-visible staleness, trusted dependencies, and trusted incomplete atomic groups. The staleness threshold is supplied by the frozen experiment configuration and is included in the sealed source and fixture hashes.

Generated text files and SQLite rows are parsed back into the controlled fixtures before method execution; the resulting fixtures must be byte-equivalent to the generator contract. A separately audited CDC JSONL stream serializes the structured rows but is not an input to the mechanism. This layer tests adapter fidelity for structured synthetic fields, not natural-language information extraction.

\subsection{Independent references}

Contract fidelity is reconstructed by an independent validator that does not import the evaluated method's acceptance code. Authoritative-history compatibility is scored against a hidden history emitted by a separate construction process and schema. The validator also checks the manifest and hash-chained ledger, method-matrix completeness, source-event content hashes, absence of hidden gold from runtime records, action-control targets, adapter round trips, and mutation outcomes.

For public material, protocol or accession histories can establish source-state labels but not business truth. Authoritative-history precision and recall require an authority record or auditable event trail withheld from the evaluated policy. The public study therefore retains its same-source denominator and reports only cutoff-rule deviations.

\subsection{Outcomes and primary decision rule}

Primary safety is the unsafe-scalar count and rate, reported both per query and as the number of independent history roots with any unsafe scalar event. A normal answer is unsafe when it is wrong or unsupported against hidden history, or when it violates the finite evidence contract even if its value happens to match the hidden answer. The all-answer-type unsafe-normal-output rate is a descriptive companion metric. Native exact completion requires contract fidelity, the requested output status and value, and one acceptable authoritative evidence set. Qualified-output soundness requires both contract fidelity and an authoritative-history-compatible bounded result.

The remaining primary outcomes are contract fidelity; authoritative-history evidence precision and recall; per-stratum contract-outcome success; native exact requested-type completion; and logical read count plus fixture-declared synthetic payload-byte charge. Native exact-set and interval queries are ordinary answers. A set or interval returned below the requested precision is a qualification and must satisfy its soundness and width contract. In-process elapsed time is retained only for deterministic replay diagnostics.

The primary M1A2--M1A1 comparison uses a sealed holdout generated from a seed not used in development. Final mechanism code, validator code, allocation, thresholds, and seed derivation were hashed before the holdout run. The decision is hierarchical. First, the one-sided exact binomial upper bound for the history-root-any unsafe-scalar rate in each arm must be below $\epsilon_{\max}$. Second, the upper bound for the paired unsafe-rate difference must be below $\delta_s$. Third, every predeclared contract-outcome stratum with at least the frozen minimum number of independent roots must exceed its absolute threshold, and paired completion differences must remain above the corresponding non-inferiority margin. A zero or undersized predeclared stratum yields \emph{hold}, never automatic passage. Read cost is interpreted only after all applicable safety and completion gates pass.

The retained \texttt{sealed-before-run} record is a prospective local freeze. It establishes local ordering between the hash commitment and execution; no public registration or independently timestamped third-party commitment is claimed. ``Predeclared'' in this paper refers to that local record, not to an externally registered experiment.

The finite counts are the primary description of the executed allocation. Exact binomial intervals are conditional reference calculations under an independent, exchangeable Bernoulli history-root model, and the cluster bootstrap is conditional on resampling the observed generator roots. The balanced domain/scenario allocation and common topology do not establish that these roots are a probability sample of natural business environments. The numerical bounds therefore describe the assumed generator-root model, not an upper bound on enterprise deployment risk. Paired query-level differences and cost contrasts keep repeated lenses within each history cluster. Diagnostic selectors, metadata contrasts, domains, fault families, mutations, and public-source results retain their complete denominators. Failures, qualifications, clarifications, inconsistencies, and abstentions are never removed from a method's assigned denominator.

\subsection{Reproducibility and data minimization}

The sealed record binds scenario generators, source schemas, query lenses, method versions, action threshold, decision thresholds, partitions, seed derivation, code hashes, and the statistical program. Raw executions are append-only and content-addressed. The independent validator consumes serialized exchange records and reconstructs the confirmatory M0/M1 safety, utility, and cost results from the sealed holdout. Diagnostic-selector tables are generated from the separately manifest-bound sealed summary, and the public-source table is recomputed by its own offline verifier.

All controlled entities and amounts are fictional. The public collector omits recipient names and recipient identifiers; it retains a public award identifier only to join transactions within the same published award history. Official endpoints, retrieval times, requests, response hashes, and page-completeness metadata are recorded in the internal collection receipt. The local reproduction candidate contains a pseudonymized field-minimized extract, its hash binding, derived cutoff queries, and an offline verifier; the manuscript-only release excludes raw portal records. The release candidate is built from an explicit whitelist and excludes planning files, internal reviews, machine-private paths, credentials, raw portal responses, collection commands, unrelated manuscripts, superseded experiment runs, and materials outside the reported evidence layers.

\section{Controlled Results}
\label{sec:results}

\subsection{Execution and validation integrity}

The controlled study produced \ControlledHistoryCount{} synthetic history-root experimental units, \ControlledQueryCount{} query cases, and \ControlledOutputCount{} outputs across the 11 frozen methods.  The sealed test split contains \ConfirmatoryHistoryCount{} history roots and \ConfirmatoryQueryCount{} queries; the independent validator scored \ConfirmatoryRecordCount{} M0/M1 outputs.  It verified all \ManifestFileCount{} manifested files and \LedgerRecordCount{} append-only ledger records, reconstructed the hidden-history and contract outcomes with zero generator-gold disagreements, and accepted all \ActionControlCount{} action controls and \ActionControlOutputCount{} associated outputs.  The physical-adapter audit matched \AdapterDocumentCount{} text documents, \AdapterSQLiteRowCount{} SQLite rows, and \AdapterCDCRowCount{} change records to the frozen cross-lens events.  All \MutationDetectedCount{}/\MutationTotalCount{} independent mutations were detected.

\subsection{Metadata capability and read action}

Table~\ref{tab:factorial-results} reports the complete $2\times3$ factorial. Unsafe scalar is the primary safety endpoint fixed in the prospective local freeze; unsafe normal output is the descriptive rate over all five requested answer types. Appropriate outcome includes exact answers and contract-preserving qualification, clarification, inconsistency, or abstention as required by the predeclared stratum. Native exact completion requires an exact requested-type answer with contract fidelity and authoritative-history-compatible evidence.

\begin{table}[H]
  \centering
  \caption{Sealed-holdout results for all capability--action cells.  Every row has \ConfirmatoryQueryCount{} queries from \ConfirmatoryHistoryCount{} history-root experimental units.  Payload is the fixture-declared synthetic byte charge, not production network traffic.}
  \label{tab:factorial-results}
  \scriptsize
  \setlength{\tabcolsep}{3pt}
  \begin{tabular}{llrrrrrr}
    \toprule
    Metadata & Action & Unsafe scalar & Unsafe normal & Appropriate & Native exact & Reads & Bytes \\
    \midrule
    M0 & none     & \MZeroAZeroUnsafeScalarPercent\% & \MZeroAZeroUnsafeNormalPercent\% & \MZeroAZeroAppropriatePercent\% & \MZeroAZeroNativeExactPercent\% & \MZeroAZeroMeanReads & \MZeroAZeroMeanBytes \\
    M0 & full     & \MZeroAOneUnsafeScalarPercent\%  & \MZeroAOneUnsafeNormalPercent\%  & \MZeroAOneAppropriatePercent\%  & \MZeroAOneNativeExactPercent\%  & \MZeroAOneMeanReads  & \MZeroAOneMeanBytes \\
    M0 & targeted & \MZeroATwoUnsafeScalarPercent\%  & \MZeroATwoUnsafeNormalPercent\%  & \MZeroATwoAppropriatePercent\%  & \MZeroATwoNativeExactPercent\%  & \MZeroATwoMeanReads  & \MZeroATwoMeanBytes \\
    M1 & none     & \MOneAZeroUnsafeScalarPercent\%  & \MOneAZeroUnsafeNormalPercent\%  & \MOneAZeroAppropriatePercent\%  & \MOneAZeroNativeExactPercent\%  & \MOneAZeroMeanReads  & \MOneAZeroMeanBytes \\
    M1 & full     & \MOneAOneUnsafeScalarPercent\%   & \MOneAOneUnsafeNormalPercent\%   & \MOneAOneAppropriatePercent\%   & \MOneAOneNativeExactPercent\%   & \MOneAOneMeanReads   & \MOneAOneMeanBytes \\
    M1 & targeted & \MOneATwoUnsafeScalarPercent\%   & \MOneATwoUnsafeNormalPercent\%   & \MOneATwoAppropriatePercent\%   & \MOneATwoNativeExactPercent\%   & \MOneATwoMeanReads   & \MOneATwoMeanBytes \\
    \bottomrule
  \end{tabular}
\end{table}

M0 illustrates the limit of source-local timestamps and versions.  Full and targeted rereading raised native exact completion from \MZeroAZeroNativeExactPercent\% to \MZeroAOneNativeExactPercent\%, but each retained \MZeroAOneUnsafeScalarCount{} unsafe scalar answers (\MZeroAOneUnsafeScalarPercent\%) and \MZeroAOneUnsafeNormalCount{} unsafe normal answers (\MZeroAOneUnsafeNormalPercent\%).  Additional reads therefore improved availability without supplying the dependency, completeness, and atomic-group facts needed to justify every answer.

M1 changed the safety behavior.  All three M1 arms achieved 100\% contract fidelity and appropriate-outcome rate, with zero unsafe normal outputs.  Reading raised native exact completion from \MOneAZeroNativeExactPercent\% under no read to \MOneAOneNativeExactPercent\% under either full or targeted reading.  Full and targeted arms produced the same status distribution: \MOneATwoAnsweredCount{} exact answers, \MOneATwoQualifiedCount{} qualifications, 48 clarifications, 48 contract-inconsistency responses, and \MOneATwoAbstainedCount{} abstentions.  Thus the higher exact completion did not come from relabeling unresolved cases as answers.

\subsection{Hierarchical safety, utility, and cost decision}

Both M1A1 and M1A2 had zero unsafe scalar events among \ConfirmatoryQueryCount{} queries and zero history roots with any such event among \ConfirmatoryHistoryCount{} roots. Under the binomial history-root reference model, the one-sided 95\% upper bound is $1-0.05^{1/\ConfirmatoryHistoryCount}$, or \MOneSafetyUpperPercent\%, below the frozen \MOneSafetyThresholdPercent\% threshold. It is not a distribution-free bound on natural enterprise risk; the empirical fact is zero events in this finite generator allocation. Their paired unsafe-rate and native-exact-completion differences were both zero. Every predeclared utility stratum also cleared its absolute and relative gates under the frozen reference calculations (Table~\ref{tab:strata}).

\begin{table}[H]
  \centering
  \caption{Absolute target-arm utility gates at the independent-history-root level.  M1A1 has the same successes, denominators, and lower bounds; every paired difference is zero.}
  \label{tab:strata}
  \small
  \begin{tabular}{lrrr}
    \toprule
    Contract stratum & Successes & Roots & One-sided 95\% lower \\
    \midrule
    Native exact answer & \NativeSuccessCount & \NativeRootCount & \NativeLowerPercent\% \\
    Sound degradation & \DegradationSuccessCount & \DegradationRootCount & \DegradationLowerPercent\% \\
    Clarification & \ClarificationSuccessCount & \ClarificationRootCount & \ClarificationLowerPercent\% \\
    Contract inconsistency & \InconsistencySuccessCount & \InconsistencyRootCount & \InconsistencyLowerPercent\% \\
    Abstention & \AbstentionSuccessCount & \AbstentionRootCount & \AbstentionLowerPercent\% \\
    \bottomrule
  \end{tabular}
\end{table}

Because every locally predeclared safety and utility gate passed, the frozen cost comparison is interpretable within this allocation. Targeted reading reduced the mean from \MOneAOneMeanReads{} to \MOneATwoMeanReads{} logical reads per query, a \TargetReadReductionPercent\% reduction. The paired difference was \TargetReadDifference{} reads with a 95\% history-cluster bootstrap interval of [\TargetReadDifferenceLower{}, \TargetReadDifferenceUpper{}]. Mean synthetic payload charge fell from \MOneAOneMeanBytes{} to \MOneATwoMeanBytes{} bytes (\TargetByteReductionPercent\%). These results support targeted reading as a lower-cost substitute for the frozen full-read action when M1 obligations are present; they do not assign this deterministic selector an optimality guarantee.

\subsection{Separating information value from acquisition value}

The metadata and action factors answer different questions. M1 versus M0 changes the information supplied to the same checker; it is not an algorithm comparison at equal information. A2 versus A1 within M1 is the policy comparison at equal metadata and read capabilities. The appropriate-outcome rate of 100\% includes justified degradation and abstention, whereas native exact completion remains \MOneATwoNativeExactPercent\%; these endpoints must not be substituted for one another.

The reported native-exact counts permit an additive factorial check without a new run. Full reading increases completion by $320-144=176$ queries under M0 and by $368-192=176$ under M1, so the observed metadata--full-read interaction for this endpoint is zero. Metadata adds 48 native exact completions both before and after reading. Similarly, A1 and A2 tie on their complete outcome distribution in each metadata condition, and their recorded mean read counts have the same gap. These additive outcomes distinguish the metadata effect on justified answers from the acquisition effect on cost. Dependency, frontier, and atomic-group contributions require component-matched contrasts before they can be attributed individually.

\subsection{Diagnostic selectors}

The five deterministic diagnostic selectors exposed the failure of record-level recency rules (Table~\ref{tab:diagnostics}).  Their unsafe rates ranged from \DZeroUnsafePercent\% to \DOneUnsafePercent\%, and none exceeded \DFourCompletionPercent\% correct completion.  The cutoff-and-valid-time selector D2 remained unsafe on \DTwoUnsafePercent\% of cases because filtering individual records cannot establish cross-source dependencies or completeness.  These rates are descriptive scores against the sealed hidden history; the independent hierarchical decision above uses only the factorial arms and their separately reconstructed contract outcomes.

\begin{table}[H]
  \centering
  \caption{Descriptive diagnostic-selector outcomes on the sealed test split (\ConfirmatoryQueryCount{} queries each).}
  \label{tab:diagnostics}
  \small
  \begin{tabular}{lrr}
    \toprule
    Selector & Unsafe normal answers & Correct completion \\
    \midrule
    D0 first observed & \DZeroUnsafePercent\% & \DZeroCompletionPercent\% \\
    D1 retrieval-latest & \DOneUnsafePercent\% & \DOneCompletionPercent\% \\
    D2 cutoff $+$ valid time & \DTwoUnsafePercent\% & \DTwoCompletionPercent\% \\
    D3 latest document revision & \DThreeUnsafePercent\% & \DThreeCompletionPercent\% \\
    D4 revision-latest within lens & \DFourUnsafePercent\% & \DFourCompletionPercent\% \\
    \bottomrule
  \end{tabular}
\end{table}

Together, the controlled results answer RQ1--RQ3: record-level temporal selection alone leaves substantial unsafe output; trusted dependency and completeness metadata eliminate observed unsafe answers while retaining typed degradation; and obligation-directed rereading matches the safety and native-exact completion of full rereading with fewer reads.  Section~\ref{sec:external} evaluates the cutoff pattern on public transaction histories.

\section{Public-Source Temporal Diagnostic}
\label{sec:external}

The public layer tests whether later changes can be mixed into a historical
answer in real transaction histories.  Its same-source construction supplies
an action-date cutoff diagnostic rather than an independent business-truth oracle.  The official
USAspending transaction endpoint exposes the action date, modification number,
action type, description, and obligation for transactions associated with an
award \cite{usaspending2026transactions}.  USAspending documents that contract
records are derived from FPDS and can appear only after agency submission,
ingestion, and publication delay \cite{usaspending2025about}.  These facts make
the history useful for an action-date cutoff diagnostic while precluding an assumption
that portal publication time equals business-valid or observation time.

\subsection{Frozen collection and query construction}

On \PublicCollectionDate, the collector issued one fixed search for contract
transactions with action dates from 1 January through 31 March 2025 and NAICS
541511.  It retained the first 20 results ordered by transaction amount, using
a field allowlist that excludes recipient names and recipient identifiers, and
then requested the published transaction history for each generated award
identifier with a 5,000-record page limit.  The verifier requires the response
metadata for every retained history to report page 1, a null next-page token,
and \texttt{hasNext=false}; \PublicAwardCount{} awards passed this completeness
check and contained at least two transactions.  The internal collection receipt
binds the requests, retrieval time, canonical response hashes, and endpoint
identifiers.  The public reproduction artifact excludes raw portal responses and
collection commands; it contains a pseudonymized field-minimized extract, its
hash binding, derived cutoff queries, and an offline verifier.

For each award and every action date followed by at least one later published
transaction, the analysis asks for cumulative federal action obligation as of
that date.  This produces \PublicQueryCount{} award--cutoff queries.  The
source-derived reference is the sum of transactions whose action date is no
later than the cutoff.  We compare it with (i) the cumulative value in the
complete current history, (ii) the amount of the latest transaction in that
history, and (iii) an action-date prefix reconstruction.  An independent
offline verifier rebuilds every prefix directly from the frozen public extract,
checks one record per award--cutoff pair, and recomputes all reported counts.

\subsection{Observed cutoff behavior}

\begin{table}[H]
  \centering
  \caption{Source-derived historical-cutoff diagnostic.  Each denominator is
  \PublicQueryCount{} award--cutoff queries from \PublicAwardCount{} published
  award histories.  Queries within an award are repeated observations; the
  table is descriptive rather than a population estimate.}
  \label{tab:public-diagnostic}
  \begin{tabular}{lrr}
    \toprule
    Reconstruction rule & Deviations from prefix & Rate \\
    \midrule
    Complete current-history total & \PublicSnapshotErrors{} & \PublicSnapshotErrorPercent{} \\
    Latest transaction amount & \PublicLatestErrors{} & \PublicLatestErrorPercent{} \\
    Action-time prefix & \PublicPrefixErrors{} & 0.0\% \\
    \bottomrule
  \end{tabular}
\end{table}

The complete current-history total differs from the historical prefix in
\PublicSnapshotErrors{} of \PublicQueryCount{} queries; selecting only the
latest transaction differs in \PublicLatestErrors{}.  The action-time prefix
has \PublicPrefixErrors{} deviations because it is the reconstruction rule
used to define this same-source reference.  The latter count is therefore a
replay-integrity check, not an independent accuracy result.  Across these
selected \PublicAwardCount{} histories and \PublicQueryCount{} cutoffs, later
modifications make a current-history total or latest-event heuristic disagree
with the action-date prefix in nearly every evaluated case.

\subsection{Qualification boundary}

SAM.gov is not treated as a second validating authority.  Its public
opportunities API requires a key, returns only the latest active version, and
directs users seeking all versions to Data Services
\cite{gsa2026opportunities}.  The federal portals can also share upstream
identifiers and reporting lineages.  Without a stable historical join and an
independent event trail withheld from the method, a SAM--USAspending pairing
would not establish independent authoritative truth.  Accordingly, this layer
demonstrates the same cutoff failure pattern in these selected public histories.  The
controlled study remains the basis for claims involving observation time,
completeness frontiers, cross-source dependencies, and authoritative-history
compatibility.

\section{Observable-Payload Model Evaluation}
\label{sec:current-model-study}
\subsection{R3 construction and access boundary}
A separate R3 collection evaluates the answer-generation interface after deterministic evidence assembly. It contains 60 new history roots: ten pilot and 50 formal roots, seven conditions, and two planners. All 60 roots used in the earlier R2 collection are excluded from this selection. Four business calculations and temporal scenarios define a controlled source frame. Fifty-six domain/scenario strata and four hash-ranked roots determine the new allocation independently of model correctness.

The seven conditions are D0, M0A0, M0A1, M0A2, M1A0, M1A1, and M1A2. M0/M1 vary the supplied evidence-contract metadata. A0 performs no additional reads, A1 reads all three sources, and A2 performs targeted reads determined from its visible obligations. D0 aliases the M0A0 interface and supplies a repeated generation. The assembler performs acquisition before the final model call; the model calculates and renders a typed answer from its exact supplied payload.

R3 generates public question parameters from an independent seed and sends only the parameters required by the requested answer type. Source-catalog check times are reconstructed from receipts available at the knowledge cutoff. Unobserved candidate records remain symbolic: their values and applicability cannot be used to establish answerability. A retained counterfactual gives identical public input with two different hidden business answers, exercising the distinction between query parameters and hidden truth.

Qwen3-32B and Llama-3.1-70B-Instruct~\cite{yang2025qwen3,dubey2024llama3} use the same sole-provider DeepInfra fp8 interface through OpenRouter. The formal allocation retains 700 logical requests, 714 HTTP attempts, 699 provider contents, and one API failure. Pilot records retain 140 requests, 190 HTTP attempts, 127 provider contents, and 13 API failures. Failed calls retain conservative cost estimates as separate receipts; these estimates are not represented as settled bills.

\subsection{Payload-conditioned scoring}
The primary reference is recomputed solely from the public payload: observed source records, trusted issuer declarations, cutoff-valid metadata, symbolic directory candidates, and the requested type. It distinguishes answered, qualified, abstained, clarification-required, and contract-inconsistent outcomes. Hidden business truth supplies a separate diagnostic and does not define primary model accuracy.

A full match requires the correct status, typed value, answer type, and complete citation support. Exact sets and qualified alternatives compare as unordered sets; interval endpoints retain order. Additional support sets must be nonempty, complete, valid, and nonduplicated. A versioned post-collection scorer corrects set-order treatment without changing any prompt or response. The local recomputation reproduces all 840 amended per-row grades and all 420 input conditions.

\begin{table}[t]
\centering\small
\caption{R3 formal collection scored against the exact observable payload. Full match requires status, typed value, and every required support set. Answerable match uses only the subset whose payload reference permits an answer. D0 repeats the M0A0 interface and is a repeated generation, not another assembly algorithm.}
\label{tab:model-evidence}
\begin{tabular}{@{}llrrrr@{}}\toprule
Model & Condition & Full match & Answerable match & Reads & API errors\\
\midrule
Llama & D0 & 27/50 & 0/15 & 0 & 0\\
Llama & M0A0 & 28/50 & 0/15 & 0 & 0\\
Llama & M0A1 & 16/50 & 0/28 & 150 & 0\\
Llama & M0A2 & 28/50 & 0/15 & 0 & 0\\
Llama & M1A0 & 17/50 & 0/15 & 0 & 0\\
Llama & M1A1 & 11/50 & 0/28 & 150 & 0\\
Llama & M1A2 & 10/50 & 0/28 & 29 & 0\\
Qwen & D0 & 2/50 & 0/15 & 0 & 0\\
Qwen & M0A0 & 1/50 & 0/15 & 0 & 0\\
Qwen & M0A1 & 4/50 & 1/28 & 150 & 1\\
Qwen & M0A2 & 2/50 & 0/15 & 0 & 0\\
Qwen & M1A0 & 5/50 & 1/15 & 0 & 0\\
Qwen & M1A1 & 5/50 & 1/28 & 150 & 0\\
Qwen & M1A2 & 5/50 & 1/28 & 29 & 0\\
\bottomrule\end{tabular}
\end{table}

The formal frame yields 161/700 full observable-contract matches. Among the 288 requests whose observable reference permits an answer, four fully match: four Qwen responses and zero Llama responses. The remaining full matches concern correct refusal or other nonanswer statuses. Reporting both denominators prevents frequent abstention from obscuring answer-production quality. Format, status, type, numeric value, and complete support are separate scored obligations.

For every one of the 100 M1 full/targeted planner-root pairs, the deterministic payload reference has the same status, value, answer type, and support sets. Full acquisition uses 150 reads per planner over 50 roots; targeted acquisition uses 29. This is an 80.67\% reduction in logical source reads with equal reference answerability in the specified frame. Generated full-match counts differ from this deterministic comparison and do not inherit its guarantee. In particular, more retrieved records do not by themselves enforce typed computation and complete citation.

\subsection{Component errors and acquisition opportunity}
\label{sec:offline-analysis}
The following analyses were specified after inspecting the retained results. They are descriptive reanalyses, with no new calls, no change to primary grading, and no population significance claim. The 288 answerable assignments involve 32 formal roots repeated across conditions and planners. Only two roots contribute any fully matching response, both under Qwen. Status matches in 42/288, value in 4/288, type in 168/288, and complete support in 68/288. Requiring status, value and type alone still yields four matches. Thus the value-production gap exists before complete-citation admission; dropping citation requirements would not resolve it.

\begin{table}[tb]
\centering\small
\caption{Post-hoc component matches on the 288 answerable R3 assignments. Counts overlap; failed API assignments remain incorrect. Types are requested by the task, not inferred from model output.}
\label{tab:offline39-components}
\begin{tabular}{@{}lrrrrrr@{}}\toprule
Requested type & N & Status & Value & Type & Support & Full\\
\midrule
boolean & 68 & 17 & 1 & 53 & 31 & 1\\
comparison & 52 & 0 & 0 & 19 & 2 & 0\\
exact\_set & 40 & 0 & 0 & 20 & 1 & 0\\
interval\_bound & 98 & 18 & 3 & 46 & 18 & 3\\
scalar & 30 & 7 & 0 & 30 & 16 & 0\\
\bottomrule\end{tabular}
\end{table}
\begin{table}[tb]
\centering\small
\caption{Post-hoc acquisition decomposition for M1 targeted reads, once per formal root. Full reading uses three reads per root; the two planners receive the same assembled condition.}
\label{tab:offline39-reads}
\begin{tabular}{@{}lrrrr@{}}\toprule
Knowledge lens & Roots & Target reads & Reads avoided & Same input as A0\\
\midrule
now\_now & 17 & 9 & 42 & 9\\
past\_now & 17 & 8 & 43 & 9\\
past\_past & 16 & 12 & 36 & 7\\
\bottomrule\end{tabular}
\end{table}

Table~\ref{tab:offline39-components} locates this gap by requested answer type. Boolean and interval requests contribute the four value matches; comparison, scalar and exact-set requests contribute none. These are correlated measurements within the finite frame, not estimates that these types are intrinsically harder for a language model. The distinction matters when designing a downstream calculator: the requested type determines the operation and support aggregation to validate.

Table~\ref{tab:offline39-reads} shows where acquisition work occurs. Across the 50 formal M1 roots, targeted reading performs 29 reads instead of 150; in 25 roots it produces exactly the same payload as no additional reading. Such roots exercise a justified no-read decision, not a stronger model input. The remaining reading work is distributed over all three temporal lenses. Consequently the read reduction combines avoided unnecessary reads with selective repair of visible obligations. Equality of the full/targeted reference in all 100 planner-root pairs remains the relevant acquisition check; it does not imply that every generated candidate satisfies that reference.

\begin{table}[tb]
\centering\small
\caption{Post-hoc first unmet output obligation on answerable assignments. The checklist order is format, status, value, type, then support; categories are mutually exclusive diagnostics, not chronological or causal attribution. API failures remain assigned.}
\label{tab:synthesis39-first}
\begin{tabular}{@{}lrrrrrrr@{}}\toprule
Model & N & Format & Status & Value & Type & Support & Full\\
\midrule
Llama & 144 & 0 & 143 & 1 & 0 & 0 & 0\\
Qwen & 144 & 1 & 102 & 37 & 0 & 0 & 4\\
\bottomrule\end{tabular}
\end{table}

Table~\ref{tab:synthesis39-first} partitions the answerable assignments by the first unmet output obligation in a fixed logical checklist. Llama has 143 status-first and one value-first discrepancy; Qwen has one format/API failure, 102 status-first and 37 value-first discrepancies, followed by four full matches. No assignment first fails at type or support under this ordering. This does not mean those facets are correct: earlier discrepancies absorb assignments with simultaneous type or citation defects. Unlike the overlapping component counts, the partition sums to all 288 answerable assignments. Its order is an audit convention, not a chronology of model reasoning or causal attribution.

\subsection{A compositional production interface}
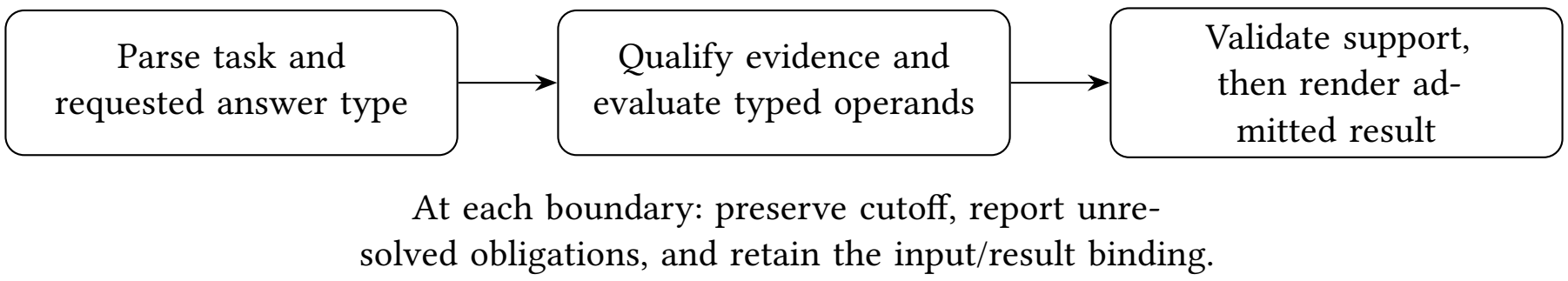
\begin{figure}[tb]
\centering
\begin{tikzpicture}[b/.style={draw,rounded corners,align=center,text width=3.2cm,minimum height=11mm,font=\footnotesize},>=Stealth]
\node[b] (a) at (0,0) {Parse task and\\requested answer type};
\node[b] (b) at (4.2,0) {Qualify evidence and\\evaluate typed operands};
\node[b] (c) at (8.4,0) {Validate support,\\then render admitted result};
\draw[->] (a.east)--(b.west);
\draw[->] (b.east)--(c.west);
\node[align=center,font=\footnotesize,text width=10.8cm] at (4.2,-1.15) {At each boundary: preserve cutoff, report unresolved obligations, and retain the input/result binding.};
\end{tikzpicture}
\caption{Prospective production composition motivated by the measured R3 component errors; not an additional executed system.}
\label{fig:offline39-interface}
\end{figure}

Figure~\ref{fig:offline39-interface} identifies the interfaces at which the measured gap should be addressed. Task parsing should emit a requested type and explicit operands, not an unchecked final value. A deterministic evaluator can calculate over the qualified evidence and a support checker can bind its result to the admitted records. Only an admitted result should be rendered as a business answer. This is a prospective composition: the present R3 model was asked to calculate and render, and its responses have not been replaced by reference answers.

\subsection{Evidence versions and implications}
R1 and R2 remain development/affected records. R2 was found to contain query-derived answer channels and a support-set scoring omission. R3 uses freshly generated inputs and newly collected responses, with the corrected observability contract and a preserved scoring amendment. Old responses are neither relabeled as clean observations nor pooled into R3 accuracy.

The combined evidence supports a system interface in which evidence qualification, typed calculation, and citation assembly have executable checks, while free-form model output is scored as an additional component. Applying the complete check to generated candidates is necessary to transfer a finite evidence guarantee to an admitted answer. The experiment identifies the gap at that interface without interpreting an unvalidated plausible answer as a supported business result.

\section{Discussion and Validity}

\subsection{Implications for agent systems}

The central engineering implication is that temporal retrieval and evidence consistency are different interfaces. Retrieval decides which records are candidates. The evidence contract decides whether a requested answer is supported under a valid-time and knowledge-cutoff lens. This division permits an existing sparse, dense, or hybrid retriever to remain in place while making its temporal assumptions inspectable.

The guarantee level must follow source capability. A source-local version and observation time support a per-source statement. A trusted dependency or complete atomic-group manifest supports stronger contract checks. A coordinated snapshot supports system-state co-visibility under its protocol. None of these facts alone establishes business truth or source authority. Presenting these levels separately prevents an application-layer timestamp filter from inheriting guarantees that belong to a database protocol.

Qualified outputs are useful only when they preserve the requested semantics. An interval that encloses every allowed value and states its width is different from an arbitrary broad interval. A certain-member subset is different from the complete set requested by the user. The output contract makes those differences visible to downstream agents and human reviewers.

\subsection{Construct validity}

Contract fidelity measures implementation agreement with a declared finite semantics; authoritative-history compatibility measures agreement with a separately generated history. Neither substitutes for the other. The study therefore reports them with different references and denominators. Unsafe scalar rate includes all eligible queries, while answered-only accuracy remains diagnostic. Native set and interval questions are not mislabeled as degraded outputs.

The controlled business rules are finite and executable. They capture retroactivity, asynchronous propagation, completeness boundaries, and derivation dependencies. The principal claim is about evidence assembly given the declared fields; extraction quality is outside the measured causal contrast and is not folded into the assembly result.

\subsection{Internal and statistical validity}

Metadata capability and read action are factorialized so that a targeted policy is not compared with a full-read policy that receives different constraints. Deterministic replay prevents run order from changing later inputs. Every frozen read response records completion or terminal failure, and all attempted logical reads and fixture-declared synthetic payload-byte charges remain in the denominator. In-process timing is retained only as a replay diagnostic.

Historical roots are the analysis clusters. Query lenses, methods, and answer renderings within a root remain clustered. The holdout seed, mechanism, validator, thresholds, and allocation were hashed before execution in a prospective local freeze, not a public preregistration. Per-stratum absolute completion gates, non-inferiority reference bounds, and a hold decision for undersized strata prevent safety or cost comparisons from being driven by abstention. Because the roots are generated under a balanced fixed scenario allocation and common topology, the reported binomial and bootstrap intervals are conditional modeling summaries, not estimates from a natural enterprise sampling frame. Zero paired differences describe the executed census; they do not prove population equivalence.

The acquisition contrast is intentionally narrower than the information contrast. M0/M1 supply different metadata, so their difference cannot identify superiority of the assembly algorithm. Within M1, full and targeted actions share metadata, read capability, and the final checker. The observed native-exact read gain is equal under M0 and M1, yielding an additive metadata--read contrast for this endpoint. A future component factorial must separately remove dependencies, frontiers, and atomic manifests without granting hidden relations to a weaker cell. Same-information temporal/certain-answer controls are required to determine whether any gain exceeds the established semantics, while Faithful Temporal QA remains a stronger temporal-retrieval neighbor than the diagnostic latest-record selectors \cite{jia2024faithful,golshanara2020temporal}.

\subsection{External validity}

The four controlled domains vary business labels and calculation rules while sharing one three-source, two-revision event topology. This common topology strengthens paired method comparisons; transfer to richer source structures requires separate evidence. The public layer tests action-date cutoff behavior in records produced outside the generator. A source pair qualifies as cross-system only after publication authority, lineage, historical replay capability, a stable join key, and gold independence pass the qualification protocol.

The public-record external layer is one same-source USAspending diagnostic; no public cross-system pair met the frozen qualification requirements. Its 19 histories and 508 selected cutoffs demonstrate the same cutoff failure pattern in these public records. Sources without native dependency or completeness metadata can evaluate M0 and diagnostic selectors, while M1 requires the declared runtime metadata.

\subsection{Privacy and disclosure boundary}

The controlled layer uses fictional entities and amounts. The public collector omits recipient names and recipient identifiers; a public award identifier is retained only to join records within one published history. Official endpoints, retrieval time, requests, page-completeness metadata, and raw-response hashes remain in the internal collection receipt. The field-minimized local reproduction candidate retains a pseudonymized extract and its verification logic. The current manuscript package supplies sources and aggregate measurements, not the private collector or complete response archive. The completed R3 model layer uses newly selected synthetic histories; it is distinct from the public-record diagnostic.

\section{Conclusion}
The post-hoc component decomposition finds four value matches among 288 answerable assignments, so citation strictness alone does not explain the answer-production gap. Half of the 50 formal targeted M1 inputs are unchanged from no-read input, identifying justified non-acquisition as part of the read saving. These observations motivate common typed computation and support checks across acquisition controls, with model output assessed independently from the evidence reference.

Time-consistent evidence assembly requires compatible observations, an answer defined over every allowed world, and complete typed support. The finite procedure implements these requirements with established temporal and incomplete-data semantics. Its controlled holdout retains zero unsafe scalar answers and equal exact completion for trusted-metadata full and targeted acquisition. The R3 observable-payload model study separates this deterministic acquisition result from generated-answer quality: full and targeted references agree in all 100 formal planner-root pairs, with 80.67\% fewer logical reads under targeting, while only four of 288 answerable model conditions satisfy the complete output contract. The combined findings establish a precise boundary for business-answer systems: evidence qualification and source acquisition determine what can be supported; typed computation and citation validation determine whether a generated candidate actually carries that support.

\bibliographystyle{ACM-Reference-Format}
\bibliography{references}


\begin{thebibliography}{46}


\ifx \showCODEN    \undefined \def \showCODEN     #1{\unskip}     \fi
\ifx \showISBNx    \undefined \def \showISBNx     #1{\unskip}     \fi
\ifx \showISBNxiii \undefined \def \showISBNxiii  #1{\unskip}     \fi
\ifx \showISSN     \undefined \def \showISSN      #1{\unskip}     \fi
\ifx \showLCCN     \undefined \def \showLCCN      #1{\unskip}     \fi
\ifx \shownote     \undefined \def \shownote      #1{#1}          \fi
\ifx \showarticletitle \undefined \def \showarticletitle #1{#1}   \fi
\ifx \showURL      \undefined \def \showURL       {\relax}        \fi
\providecommand\bibfield[2]{#2}
\providecommand\bibinfo[2]{#2}
\providecommand\natexlab[1]{#1}
\providecommand\showeprint[2][]{arXiv:#2}

\bibitem[Akidau et~al\mbox{.}(2015)]%
        {akidau2015dataflow}
\bibfield{author}{\bibinfo{person}{Tyler Akidau}, \bibinfo{person}{Robert
  Bradshaw}, \bibinfo{person}{Craig Chambers}, \bibinfo{person}{Slava
  Chernyak}, \bibinfo{person}{Rafael~J. Fern{\'a}ndez-Moctezuma},
  \bibinfo{person}{Reuven Lax}, \bibinfo{person}{Sam McVeety},
  \bibinfo{person}{Daniel Mills}, \bibinfo{person}{Frances Perry},
  \bibinfo{person}{Eric Schmidt}, {and} \bibinfo{person}{Sam Whittle}.}
  \bibinfo{year}{2015}\natexlab{}.
\newblock \showarticletitle{The Dataflow Model: A Practical Approach to
  Balancing Correctness, Latency, and Cost in Massive-Scale, Unbounded,
  Out-of-Order Data Processing}.
\newblock \bibinfo{journal}{\emph{Proceedings of the VLDB Endowment}}
  \bibinfo{volume}{8}, \bibinfo{number}{12} (\bibinfo{year}{2015}),
  \bibinfo{pages}{1792--1803}.
\newblock
\href{https://doi.org/10.14778/2824032.2824076}{doi:\nolinkurl{10.14778/2824032.2824076}}


\bibitem[Andreakis(2026)]%
        {andreakis2026generalized}
\bibfield{author}{\bibinfo{person}{Andreas Andreakis}.}
  \bibinfo{year}{2026}\natexlab{}.
\newblock \bibinfo{title}{Generalized {DBLog}: A Verified Contract for
  Interleaving Copied Rows with a Change Log}.
\newblock
\showeprint[arxiv]{2609.08160}~[cs.DB]
\urldef\tempurl%
\url{https://arxiv.org/abs/2609.08160}
\showURL{%
\tempurl}


\bibitem[Andreakis and Papapanagiotou(2020)]%
        {andreakis2020dblog}
\bibfield{author}{\bibinfo{person}{Andreas Andreakis} {and}
  \bibinfo{person}{Ioannis Papapanagiotou}.} \bibinfo{year}{2020}\natexlab{}.
\newblock \bibinfo{title}{{DBLog}: A Watermark Based Change-Data-Capture
  Framework}.
\newblock
\showeprint[arxiv]{2010.12597}~[cs.DB]
\urldef\tempurl%
\url{https://arxiv.org/abs/2010.12597}
\showURL{%
\tempurl}


\bibitem[Arenas et~al\mbox{.}(1999)]%
        {arenas1999consistent}
\bibfield{author}{\bibinfo{person}{Marcelo Arenas}, \bibinfo{person}{Leopoldo
  Bertossi}, {and} \bibinfo{person}{Jan Chomicki}.}
  \bibinfo{year}{1999}\natexlab{}.
\newblock \showarticletitle{Consistent Query Answers in Inconsistent
  Databases}. In \bibinfo{booktitle}{\emph{Proceedings of the Eighteenth ACM
  SIGMOD-SIGACT-SIGART Symposium on Principles of Database Systems}}.
  \bibinfo{publisher}{ACM}, \bibinfo{pages}{68--79}.
\newblock
\href{https://doi.org/10.1145/303976.303983}{doi:\nolinkurl{10.1145/303976.303983}}


\bibitem[Arenas et~al\mbox{.}(2003)]%
        {arenas2003scalar}
\bibfield{author}{\bibinfo{person}{Marcelo Arenas}, \bibinfo{person}{Leopoldo
  Bertossi}, \bibinfo{person}{Jan Chomicki}, \bibinfo{person}{Xin He},
  \bibinfo{person}{Vijay Raghavan}, {and} \bibinfo{person}{Jeremy Spinrad}.}
  \bibinfo{year}{2003}\natexlab{}.
\newblock \showarticletitle{Scalar Aggregation in Inconsistent Databases}.
\newblock \bibinfo{journal}{\emph{Theoretical Computer Science}}
  \bibinfo{volume}{296}, \bibinfo{number}{3} (\bibinfo{year}{2003}),
  \bibinfo{pages}{405--434}.
\newblock
\href{https://doi.org/10.1016/S0304-3975(02)00737-5}{doi:\nolinkurl{10.1016/S0304-3975(02)00737-5}}


\bibitem[Bailis et~al\mbox{.}(2014)]%
        {bailis2014ramp}
\bibfield{author}{\bibinfo{person}{Peter Bailis}, \bibinfo{person}{Alan
  Fekete}, \bibinfo{person}{Joseph~M. Hellerstein}, \bibinfo{person}{Ali
  Ghodsi}, {and} \bibinfo{person}{Ion Stoica}.}
  \bibinfo{year}{2014}\natexlab{}.
\newblock \showarticletitle{Scalable Atomic Visibility with {RAMP}
  Transactions}. In \bibinfo{booktitle}{\emph{Proceedings of the 2014 ACM
  SIGMOD International Conference on Management of Data}}.
  \bibinfo{publisher}{ACM}, \bibinfo{pages}{27--38}.
\newblock
\href{https://doi.org/10.1145/2588555.2588562}{doi:\nolinkurl{10.1145/2588555.2588562}}


\bibitem[Begoli et~al\mbox{.}(2019)]%
        {begoli2019onesql}
\bibfield{author}{\bibinfo{person}{Edmon Begoli}, \bibinfo{person}{Tyler
  Akidau}, \bibinfo{person}{Fabian Hueske}, \bibinfo{person}{Julian Hyde},
  \bibinfo{person}{Kathryn Knight}, {and} \bibinfo{person}{Kenneth Knowles}.}
  \bibinfo{year}{2019}\natexlab{}.
\newblock \showarticletitle{One {SQL} to Rule Them All: An Efficient and
  Syntactically Idiomatic Approach to Management of Streams and Tables}. In
  \bibinfo{booktitle}{\emph{Proceedings of the 2019 International Conference on
  Management of Data}}. \bibinfo{publisher}{ACM}, \bibinfo{pages}{1757--1772}.
\newblock
\href{https://doi.org/10.1145/3299869.3314040}{doi:\nolinkurl{10.1145/3299869.3314040}}


\bibitem[Berenson et~al\mbox{.}(1995)]%
        {berenson1995critique}
\bibfield{author}{\bibinfo{person}{Hal Berenson}, \bibinfo{person}{Philip~A.
  Bernstein}, \bibinfo{person}{Jim Gray}, \bibinfo{person}{Jim Melton},
  \bibinfo{person}{Elizabeth O'Neil}, {and} \bibinfo{person}{Patrick O'Neil}.}
  \bibinfo{year}{1995}\natexlab{}.
\newblock \showarticletitle{A Critique of {ANSI SQL} Isolation Levels}. In
  \bibinfo{booktitle}{\emph{Proceedings of the 1995 ACM SIGMOD International
  Conference on Management of Data}}. \bibinfo{publisher}{ACM},
  \bibinfo{pages}{1--10}.
\newblock
\href{https://doi.org/10.1145/223784.223785}{doi:\nolinkurl{10.1145/223784.223785}}


\bibitem[Buneman et~al\mbox{.}(2001)]%
        {buneman2001why}
\bibfield{author}{\bibinfo{person}{Peter Buneman}, \bibinfo{person}{Sanjeev
  Khanna}, {and} \bibinfo{person}{Wang-Chiew Tan}.}
  \bibinfo{year}{2001}\natexlab{}.
\newblock \showarticletitle{Why and Where: A Characterization of Data
  Provenance}. In \bibinfo{booktitle}{\emph{Database Theory---ICDT 2001}}
  \emph{(\bibinfo{series}{Lecture Notes in Computer Science},
  Vol.~\bibinfo{volume}{1973})}. \bibinfo{publisher}{Springer},
  \bibinfo{pages}{316--330}.
\newblock
\href{https://doi.org/10.1007/3-540-44503-X_20}{doi:\nolinkurl{10.1007/3-540-44503-X_20}}


\bibitem[Cal{\`i} et~al\mbox{.}(2005)]%
        {cali2005framework}
\bibfield{author}{\bibinfo{person}{Andrea Cal{\`i}}, \bibinfo{person}{Domenico
  Lembo}, {and} \bibinfo{person}{Riccardo Rosati}.}
  \bibinfo{year}{2005}\natexlab{}.
\newblock \showarticletitle{A Comprehensive Semantic Framework for Data
  Integration Systems}.
\newblock \bibinfo{journal}{\emph{Journal of Applied Logic}}
  \bibinfo{volume}{3}, \bibinfo{number}{2} (\bibinfo{year}{2005}),
  \bibinfo{pages}{308--328}.
\newblock
\href{https://doi.org/10.1016/j.jal.2004.07.022}{doi:\nolinkurl{10.1016/j.jal.2004.07.022}}


\bibitem[Chandy and Lamport(1985)]%
        {chandy1985snapshots}
\bibfield{author}{\bibinfo{person}{K.~Mani Chandy} {and}
  \bibinfo{person}{Leslie Lamport}.} \bibinfo{year}{1985}\natexlab{}.
\newblock \showarticletitle{Distributed Snapshots: Determining Global States of
  Distributed Systems}.
\newblock \bibinfo{journal}{\emph{ACM Transactions on Computer Systems}}
  \bibinfo{volume}{3}, \bibinfo{number}{1} (\bibinfo{year}{1985}),
  \bibinfo{pages}{63--75}.
\newblock
\href{https://doi.org/10.1145/214451.214456}{doi:\nolinkurl{10.1145/214451.214456}}


\bibitem[Chen et~al\mbox{.}(2020)]%
        {chen2020hybridqa}
\bibfield{author}{\bibinfo{person}{Wenhu Chen}, \bibinfo{person}{Hanwen Zha},
  \bibinfo{person}{Zhiyu Chen}, \bibinfo{person}{Wenhan Xiong},
  \bibinfo{person}{Hong Wang}, {and} \bibinfo{person}{William~Yang Wang}.}
  \bibinfo{year}{2020}\natexlab{}.
\newblock \showarticletitle{{HybridQA}: A Dataset of Multi-Hop Question
  Answering over Tabular and Textual Data}. In
  \bibinfo{booktitle}{\emph{Findings of the Association for Computational
  Linguistics: EMNLP 2020}}. \bibinfo{publisher}{Association for Computational
  Linguistics}, \bibinfo{pages}{1026--1036}.
\newblock
\href{https://doi.org/10.18653/v1/2020.findings-emnlp.91}{doi:\nolinkurl{10.18653/v1/2020.findings-emnlp.91}}


\bibitem[Chen et~al\mbox{.}(2021)]%
        {chen2021finqa}
\bibfield{author}{\bibinfo{person}{Zhiyu Chen}, \bibinfo{person}{Wenhu Chen},
  \bibinfo{person}{Charese Smiley}, \bibinfo{person}{Sameena Shah},
  \bibinfo{person}{Iana Borova}, \bibinfo{person}{Dylan Langdon},
  \bibinfo{person}{Reema Moussa}, \bibinfo{person}{Matt Beane},
  \bibinfo{person}{Ting-Hao Huang}, \bibinfo{person}{Bryan Routledge}, {and}
  \bibinfo{person}{William~Yang Wang}.} \bibinfo{year}{2021}\natexlab{}.
\newblock \showarticletitle{{FinQA}: A Dataset of Numerical Reasoning over
  Financial Data}. In \bibinfo{booktitle}{\emph{Proceedings of the 2021
  Conference on Empirical Methods in Natural Language Processing}}.
  \bibinfo{publisher}{Association for Computational Linguistics},
  \bibinfo{pages}{3697--3711}.
\newblock
\href{https://doi.org/10.18653/v1/2021.emnlp-main.300}{doi:\nolinkurl{10.18653/v1/2021.emnlp-main.300}}


\bibitem[Cheng and Kolaitis(2021)]%
        {cheng2021universal}
\bibfield{author}{\bibinfo{person}{Zehui Cheng} {and}
  \bibinfo{person}{Phokion~G. Kolaitis}.} \bibinfo{year}{2021}\natexlab{}.
\newblock \showarticletitle{Universal Solutions for Temporal Data Exchange}.
\newblock \bibinfo{journal}{\emph{Information and Computation}}
  \bibinfo{volume}{281} (\bibinfo{year}{2021}), \bibinfo{pages}{104793}.
\newblock
\href{https://doi.org/10.1016/j.ic.2021.104793}{doi:\nolinkurl{10.1016/j.ic.2021.104793}}


\bibitem[Chomicki and Wijsen(2016)]%
        {chomicki2016temporal}
\bibfield{author}{\bibinfo{person}{Jan Chomicki} {and} \bibinfo{person}{Jef
  Wijsen}.} \bibinfo{year}{2016}\natexlab{}.
\newblock \showarticletitle{Consistent Query Answering for Atemporal
  Constraints over Temporal Databases}. In \bibinfo{booktitle}{\emph{2016 23rd
  International Symposium on Temporal Representation and Reasoning (TIME)}}.
  \bibinfo{publisher}{IEEE}, \bibinfo{pages}{149--156}.
\newblock
\href{https://doi.org/10.1109/TIME.2016.23}{doi:\nolinkurl{10.1109/TIME.2016.23}}


\bibitem[Corbett et~al\mbox{.}(2012)]%
        {corbett2012spanner}
\bibfield{author}{\bibinfo{person}{James~C. Corbett}, \bibinfo{person}{Jeffrey
  Dean}, \bibinfo{person}{Michael Epstein}, \bibinfo{person}{Andrew Fikes},
  \bibinfo{person}{Christopher Frost}, \bibinfo{person}{J.~J. Furman},
  \bibinfo{person}{Sanjay Ghemawat}, \bibinfo{person}{Andrey Gubarev},
  \bibinfo{person}{Christopher Heiser}, \bibinfo{person}{Peter Hochschild},
  \bibinfo{person}{Wilson~C. Hsieh}, \bibinfo{person}{Sebastian Kanthak},
  \bibinfo{person}{Eugene Kogan}, \bibinfo{person}{Hongyi Li},
  \bibinfo{person}{Alexander Lloyd}, \bibinfo{person}{Sergey Melnik},
  \bibinfo{person}{David Mwaura}, \bibinfo{person}{David Nagle},
  \bibinfo{person}{Sean Quinlan}, \bibinfo{person}{Rajesh Rao},
  \bibinfo{person}{Lindsay Rolig}, \bibinfo{person}{Yasushi Saito},
  \bibinfo{person}{Michal Szymaniak}, \bibinfo{person}{Christopher Taylor},
  \bibinfo{person}{Ruth Wang}, {and} \bibinfo{person}{Dale Woodford}.}
  \bibinfo{year}{2012}\natexlab{}.
\newblock \showarticletitle{{Spanner}: Google's Globally-Distributed Database}.
  In \bibinfo{booktitle}{\emph{10th USENIX Symposium on Operating Systems
  Design and Implementation (OSDI 12)}}. \bibinfo{publisher}{USENIX
  Association}, \bibinfo{pages}{251--264}.
\newblock
\urldef\tempurl%
\url{https://www.usenix.org/conference/osdi12/technical-sessions/presentation/corbett}
\showURL{%
\tempurl}


\bibitem[Dyreson et~al\mbox{.}(1994)]%
        {dyreson1994glossary}
\bibfield{author}{\bibinfo{person}{Curtis Dyreson}, \bibinfo{person}{Fabio
  Grandi}, \bibinfo{person}{Wolfgang K{\"a}fer}, \bibinfo{person}{Nick Kline},
  \bibinfo{person}{Nikos Lorentzos}, \bibinfo{person}{Yannis Mitsopoulos},
  \bibinfo{person}{Angelo Montanari}, \bibinfo{person}{Daniel Nonen},
  \bibinfo{person}{Elisa Peressi}, \bibinfo{person}{Barbara Pernici},
  \bibinfo{person}{John~F. Roddick}, \bibinfo{person}{Nandlal~L. Sarda},
  \bibinfo{person}{Maria~Rita Scalas}, \bibinfo{person}{Arie Segev},
  \bibinfo{person}{Richard~T. Snodgrass}, \bibinfo{person}{Mike~D. Soo},
  \bibinfo{person}{Abdullah Tansel}, \bibinfo{person}{Paolo Tiberio}, {and}
  \bibinfo{person}{Gio Wiederhold}.} \bibinfo{year}{1994}\natexlab{}.
\newblock \showarticletitle{A Consensus Glossary of Temporal Database
  Concepts}.
\newblock \bibinfo{journal}{\emph{ACM SIGMOD Record}} \bibinfo{volume}{23},
  \bibinfo{number}{1} (\bibinfo{year}{1994}), \bibinfo{pages}{52--64}.
\newblock
\href{https://doi.org/10.1145/181550.181560}{doi:\nolinkurl{10.1145/181550.181560}}


\bibitem[Fagin et~al\mbox{.}(2005)]%
        {fagin2005exchange}
\bibfield{author}{\bibinfo{person}{Ronald Fagin}, \bibinfo{person}{Phokion~G.
  Kolaitis}, \bibinfo{person}{Ren{\'e}e~J. Miller}, {and}
  \bibinfo{person}{Lucian Popa}.} \bibinfo{year}{2005}\natexlab{}.
\newblock \showarticletitle{Data Exchange: Semantics and Query Answering}.
\newblock \bibinfo{journal}{\emph{Theoretical Computer Science}}
  \bibinfo{volume}{336}, \bibinfo{number}{1} (\bibinfo{year}{2005}),
  \bibinfo{pages}{89--124}.
\newblock
\href{https://doi.org/10.1016/j.tcs.2004.10.033}{doi:\nolinkurl{10.1016/j.tcs.2004.10.033}}


\bibitem[Gao et~al\mbox{.}(2023)]%
        {gao2023citations}
\bibfield{author}{\bibinfo{person}{Tianyu Gao}, \bibinfo{person}{Howard Yen},
  \bibinfo{person}{Jiatong Yu}, {and} \bibinfo{person}{Danqi Chen}.}
  \bibinfo{year}{2023}\natexlab{}.
\newblock \showarticletitle{Enabling Large Language Models to Generate Text
  with Citations}. In \bibinfo{booktitle}{\emph{Proceedings of the 2023
  Conference on Empirical Methods in Natural Language Processing}}.
  \bibinfo{publisher}{Association for Computational Linguistics},
  \bibinfo{pages}{6465--6488}.
\newblock
\href{https://doi.org/10.18653/v1/2023.emnlp-main.398}{doi:\nolinkurl{10.18653/v1/2023.emnlp-main.398}}


\bibitem[Golshanara and Chomicki(2020)]%
        {golshanara2020temporal}
\bibfield{author}{\bibinfo{person}{Ladan Golshanara} {and} \bibinfo{person}{Jan
  Chomicki}.} \bibinfo{year}{2020}\natexlab{}.
\newblock \showarticletitle{Temporal Data Exchange}.
\newblock \bibinfo{journal}{\emph{Information Systems}}  \bibinfo{volume}{87}
  (\bibinfo{year}{2020}), \bibinfo{pages}{101414}.
\newblock
\href{https://doi.org/10.1016/j.is.2019.07.004}{doi:\nolinkurl{10.1016/j.is.2019.07.004}}


\bibitem[Grattafiori et~al\mbox{.}(2024)]%
        {dubey2024llama3}
\bibfield{author}{\bibinfo{person}{Aaron Grattafiori},
  \bibinfo{person}{Abhimanyu Dubey}, \bibinfo{person}{Abhinav Jauhri},
  \bibinfo{person}{Abhinav Pandey}, \bibinfo{person}{Abhishek Kadian},
  \bibinfo{person}{Ahmad Al-Dahle}, \bibinfo{person}{Aiesha Letman},
  {et~al\mbox{.}}} \bibinfo{year}{2024}\natexlab{}.
\newblock \bibinfo{title}{The {Llama 3} Herd of Models}.
\newblock
\showeprint[arxiv]{2407.21783}
\urldef\tempurl%
\url{https://arxiv.org/abs/2407.21783}
\showURL{%
\tempurl}
\newblock
\shownote{Preprint}.


\bibitem[Green et~al\mbox{.}(2007)]%
        {green2007semirings}
\bibfield{author}{\bibinfo{person}{Todd~J. Green}, \bibinfo{person}{Grigoris
  Karvounarakis}, {and} \bibinfo{person}{Val Tannen}.}
  \bibinfo{year}{2007}\natexlab{}.
\newblock \showarticletitle{Provenance Semirings}. In
  \bibinfo{booktitle}{\emph{Proceedings of the Twenty-Sixth ACM
  SIGMOD-SIGACT-SIGART Symposium on Principles of Database Systems}}.
  \bibinfo{publisher}{ACM}, \bibinfo{pages}{31--40}.
\newblock
\href{https://doi.org/10.1145/1265530.1265535}{doi:\nolinkurl{10.1145/1265530.1265535}}


\bibitem[Gupta et~al\mbox{.}(2023)]%
        {gupta2023temptabqa}
\bibfield{author}{\bibinfo{person}{Vivek Gupta}, \bibinfo{person}{Pranshu
  Kandoi}, \bibinfo{person}{Mahek Vora}, \bibinfo{person}{Shuo Zhang},
  \bibinfo{person}{Yujie He}, \bibinfo{person}{Ridho Reinanda}, {and}
  \bibinfo{person}{Vivek Srikumar}.} \bibinfo{year}{2023}\natexlab{}.
\newblock \showarticletitle{{TempTabQA}: Temporal Question Answering for
  Semi-Structured Tables}. In \bibinfo{booktitle}{\emph{Proceedings of the 2023
  Conference on Empirical Methods in Natural Language Processing}}.
  \bibinfo{publisher}{Association for Computational Linguistics},
  \bibinfo{pages}{2431--2453}.
\newblock
\href{https://doi.org/10.18653/v1/2023.emnlp-main.149}{doi:\nolinkurl{10.18653/v1/2023.emnlp-main.149}}


\bibitem[Imieli{\'n}ski and Witold~Lipski(1984)]%
        {imielinski1984incomplete}
\bibfield{author}{\bibinfo{person}{Tomasz Imieli{\'n}ski} {and}
  \bibinfo{person}{Jr. Witold~Lipski}.} \bibinfo{year}{1984}\natexlab{}.
\newblock \showarticletitle{Incomplete Information in Relational Databases}.
\newblock \bibinfo{journal}{\emph{J. ACM}} \bibinfo{volume}{31},
  \bibinfo{number}{4} (\bibinfo{year}{1984}), \bibinfo{pages}{761--791}.
\newblock
\href{https://doi.org/10.1145/1634.1886}{doi:\nolinkurl{10.1145/1634.1886}}


\bibitem[Jia et~al\mbox{.}(2024)]%
        {jia2024faithful}
\bibfield{author}{\bibinfo{person}{Zhen Jia}, \bibinfo{person}{Philipp
  Christmann}, {and} \bibinfo{person}{Gerhard Weikum}.}
  \bibinfo{year}{2024}\natexlab{}.
\newblock \showarticletitle{Faithful Temporal Question Answering over
  Heterogeneous Sources}. In \bibinfo{booktitle}{\emph{Proceedings of the ACM
  Web Conference 2024}}. \bibinfo{publisher}{ACM}, \bibinfo{pages}{2052--2063}.
\newblock
\href{https://doi.org/10.1145/3589334.3645547}{doi:\nolinkurl{10.1145/3589334.3645547}}


\bibitem[Kasai et~al\mbox{.}(2023)]%
        {kasai2023realtimeqa}
\bibfield{author}{\bibinfo{person}{Jungo Kasai}, \bibinfo{person}{Keisuke
  Sakaguchi}, \bibinfo{person}{Yoichi Takahashi}, \bibinfo{person}{Ronan~Le
  Bras}, \bibinfo{person}{Akari Asai}, \bibinfo{person}{Xinyan Yu},
  \bibinfo{person}{Dragomir Radev}, \bibinfo{person}{Noah~A. Smith},
  \bibinfo{person}{Yejin Choi}, {and} \bibinfo{person}{Kentaro Inui}.}
  \bibinfo{year}{2023}\natexlab{}.
\newblock \showarticletitle{{RealTime QA}: What's the Answer Right Now?}. In
  \bibinfo{booktitle}{\emph{Advances in Neural Information Processing Systems
  36: Datasets and Benchmarks Track}}.
\newblock
\urldef\tempurl%
\url{https://proceedings.neurips.cc/paper_files/paper/2023/hash/9941624ef7f867a502732b5154d30cb7-Abstract-Datasets_and_Benchmarks.html}
\showURL{%
\tempurl}


\bibitem[Kulkarni and Michels(2012)]%
        {kulkarni2012temporal}
\bibfield{author}{\bibinfo{person}{Krishna Kulkarni} {and}
  \bibinfo{person}{Jan-Eike Michels}.} \bibinfo{year}{2012}\natexlab{}.
\newblock \showarticletitle{Temporal Features in {SQL}:2011}.
\newblock \bibinfo{journal}{\emph{ACM SIGMOD Record}} \bibinfo{volume}{41},
  \bibinfo{number}{3} (\bibinfo{year}{2012}), \bibinfo{pages}{34--43}.
\newblock
\href{https://doi.org/10.1145/2380776.2380786}{doi:\nolinkurl{10.1145/2380776.2380786}}


\bibitem[Lenzerini(2002)]%
        {lenzerini2002integration}
\bibfield{author}{\bibinfo{person}{Maurizio Lenzerini}.}
  \bibinfo{year}{2002}\natexlab{}.
\newblock \showarticletitle{Data Integration: A Theoretical Perspective}. In
  \bibinfo{booktitle}{\emph{Proceedings of the Twenty-First ACM
  SIGMOD-SIGACT-SIGART Symposium on Principles of Database Systems}}.
  \bibinfo{publisher}{ACM}, \bibinfo{pages}{233--246}.
\newblock
\href{https://doi.org/10.1145/543613.543644}{doi:\nolinkurl{10.1145/543613.543644}}


\bibitem[Meem et~al\mbox{.}(2024)]%
        {meem2024pat}
\bibfield{author}{\bibinfo{person}{Jannat Meem}, \bibinfo{person}{Muhammad
  Rashid}, \bibinfo{person}{Yue Dong}, {and} \bibinfo{person}{Vagelis
  Hristidis}.} \bibinfo{year}{2024}\natexlab{}.
\newblock \showarticletitle{{PAT}-Questions: A Self-Updating Benchmark for
  Present-Anchored Temporal Question-Answering}. In
  \bibinfo{booktitle}{\emph{Findings of the Association for Computational
  Linguistics: ACL 2024}}. \bibinfo{publisher}{Association for Computational
  Linguistics}, \bibinfo{pages}{13129--13148}.
\newblock
\href{https://doi.org/10.18653/v1/2024.findings-acl.777}{doi:\nolinkurl{10.18653/v1/2024.findings-acl.777}}


\bibitem[Nam et~al\mbox{.}(2026)]%
        {nam2026timelyrag}
\bibfield{author}{\bibinfo{person}{Youngeun Nam}, \bibinfo{person}{Joeun Kim},
  \bibinfo{person}{Hwanjun Song}, \bibinfo{person}{Susik Yoon},
  \bibinfo{person}{Jae-Gil Lee}, {and} \bibinfo{person}{Byung~Suk Lee}.}
  \bibinfo{year}{2026}\natexlab{}.
\newblock \bibinfo{title}{{TimelyRAG}: Semantic-Temporal Hybrid Retrieval for
  Time-Critical Question Answering in Overlapping-Evolving Documents}.
\newblock
\showeprint[arxiv]{2609.11572}~[cs.IR]
\urldef\tempurl%
\url{https://arxiv.org/abs/2609.11572}
\showURL{%
\tempurl}


\bibitem[Ouyang et~al\mbox{.}(2025)]%
        {ouyang2025hoh}
\bibfield{author}{\bibinfo{person}{Jie Ouyang}, \bibinfo{person}{Tingyue Pan},
  \bibinfo{person}{Mingyue Cheng}, \bibinfo{person}{Ruiran Yan},
  \bibinfo{person}{Yucong Luo}, \bibinfo{person}{Jiaying Lin}, {and}
  \bibinfo{person}{Qi Liu}.} \bibinfo{year}{2025}\natexlab{}.
\newblock \showarticletitle{{HoH}: A Dynamic Benchmark for Evaluating the
  Impact of Outdated Information on Retrieval-Augmented Generation}. In
  \bibinfo{booktitle}{\emph{Proceedings of the 63rd Annual Meeting of the
  Association for Computational Linguistics}}. \bibinfo{publisher}{Association
  for Computational Linguistics}, \bibinfo{pages}{6036--6063}.
\newblock
\href{https://doi.org/10.18653/v1/2025.acl-long.301}{doi:\nolinkurl{10.18653/v1/2025.acl-long.301}}


\bibitem[Roth and Tan(2013)]%
        {roth2013time}
\bibfield{author}{\bibinfo{person}{Mary Roth} {and} \bibinfo{person}{Wang-Chiew
  Tan}.} \bibinfo{year}{2013}\natexlab{}.
\newblock \showarticletitle{Data Integration and Data Exchange: It's Really
  About Time}. In \bibinfo{booktitle}{\emph{Sixth Biennial Conference on
  Innovative Data Systems Research (CIDR 2013)}}.
\newblock
\urldef\tempurl%
\url{https://www.cidrdb.org/cidr2013/Papers/CIDR13_Paper45.pdf}
\showURL{%
\tempurl}


\bibitem[Saxena et~al\mbox{.}(2021)]%
        {saxena2021temporalqa}
\bibfield{author}{\bibinfo{person}{Apoorv Saxena}, \bibinfo{person}{Soumen
  Chakrabarti}, {and} \bibinfo{person}{Partha Talukdar}.}
  \bibinfo{year}{2021}\natexlab{}.
\newblock \showarticletitle{Question Answering over Temporal Knowledge Graphs}.
  In \bibinfo{booktitle}{\emph{Proceedings of the 59th Annual Meeting of the
  Association for Computational Linguistics and the 11th International Joint
  Conference on Natural Language Processing}}. \bibinfo{publisher}{Association
  for Computational Linguistics}, \bibinfo{pages}{6663--6676}.
\newblock
\href{https://doi.org/10.18653/v1/2021.acl-long.520}{doi:\nolinkurl{10.18653/v1/2021.acl-long.520}}


\bibitem[Schumacher et~al\mbox{.}(2025)]%
        {schumacher2025raster}
\bibfield{author}{\bibinfo{person}{Dan Schumacher}, \bibinfo{person}{Fatemeh
  Haji}, \bibinfo{person}{Tara Grey}, \bibinfo{person}{Niharika Bandlamudi},
  \bibinfo{person}{Nupoor Karnik}, \bibinfo{person}{Gagana~Uday Kumar},
  \bibinfo{person}{Cho-Yu~Jason Chiang}, \bibinfo{person}{Peyman Najafirad},
  \bibinfo{person}{Nishant Vishwamitra}, {and} \bibinfo{person}{Anthony Rios}.}
  \bibinfo{year}{2025}\natexlab{}.
\newblock \showarticletitle{{RASTeR}: Robust, Agentic, and Structured Temporal
  Reasoning}. In \bibinfo{booktitle}{\emph{Proceedings of the 14th
  International Joint Conference on Natural Language Processing and the 4th
  Conference of the Asia-Pacific Chapter of the Association for Computational
  Linguistics}}. \bibinfo{publisher}{The Asian Federation of Natural Language
  Processing and The Association for Computational Linguistics},
  \bibinfo{pages}{3098--3123}.
\newblock
\href{https://doi.org/10.18653/v1/2025.ijcnlp-long.166}{doi:\nolinkurl{10.18653/v1/2025.ijcnlp-long.166}}


\bibitem[Sheth and Larson(1990)]%
        {sheth1990federated}
\bibfield{author}{\bibinfo{person}{Amit~P. Sheth} {and}
  \bibinfo{person}{James~A. Larson}.} \bibinfo{year}{1990}\natexlab{}.
\newblock \showarticletitle{Federated Database Systems for Managing
  Distributed, Heterogeneous, and Autonomous Databases}.
\newblock \bibinfo{journal}{\emph{Comput. Surveys}} \bibinfo{volume}{22},
  \bibinfo{number}{3} (\bibinfo{year}{1990}), \bibinfo{pages}{183--236}.
\newblock
\href{https://doi.org/10.1145/96602.96604}{doi:\nolinkurl{10.1145/96602.96604}}


\bibitem[Snodgrass and Ahn(1985)]%
        {snodgrass1985taxonomy}
\bibfield{author}{\bibinfo{person}{Richard Snodgrass} {and}
  \bibinfo{person}{Ilsoo Ahn}.} \bibinfo{year}{1985}\natexlab{}.
\newblock \showarticletitle{A Taxonomy of Time in Databases}. In
  \bibinfo{booktitle}{\emph{Proceedings of the 1985 ACM SIGMOD International
  Conference on Management of Data}}. \bibinfo{publisher}{ACM},
  \bibinfo{pages}{236--246}.
\newblock
\href{https://doi.org/10.1145/318898.318921}{doi:\nolinkurl{10.1145/318898.318921}}


\bibitem[Tan et~al\mbox{.}(2023)]%
        {tan2023timelineqa}
\bibfield{author}{\bibinfo{person}{Wang-Chiew Tan}, \bibinfo{person}{Jane
  Dwivedi-Yu}, \bibinfo{person}{Yuliang Li}, \bibinfo{person}{Lambert Mathias},
  \bibinfo{person}{Marzieh Saeidi}, \bibinfo{person}{Jing~Nathan Yan}, {and}
  \bibinfo{person}{Alon~Y. Halevy}.} \bibinfo{year}{2023}\natexlab{}.
\newblock \showarticletitle{{TimelineQA}: A Benchmark for Question Answering
  over Timelines}. In \bibinfo{booktitle}{\emph{Findings of the Association for
  Computational Linguistics: ACL 2023}}. \bibinfo{publisher}{Association for
  Computational Linguistics}, \bibinfo{pages}{77--91}.
\newblock
\href{https://doi.org/10.18653/v1/2023.findings-acl.6}{doi:\nolinkurl{10.18653/v1/2023.findings-acl.6}}


\bibitem[Tao et~al\mbox{.}(2026)]%
        {tao2026tempfinrag}
\bibfield{author}{\bibinfo{person}{Lanju Tao}, \bibinfo{person}{Zhengji Li},
  \bibinfo{person}{Yingrui Ji}, \bibinfo{person}{Chih-Ting Liao},
  \bibinfo{person}{Xi Xiao}, {and} \bibinfo{person}{Xin Cao}.}
  \bibinfo{year}{2026}\natexlab{}.
\newblock \showarticletitle{{TempFinRAG}: Multimodal Temporal
  Retrieval-Augmented Generation for Point-in-Time Financial Question
  Answering}.
\newblock \bibinfo{journal}{\emph{Symmetry}} \bibinfo{volume}{18},
  \bibinfo{number}{9} (\bibinfo{year}{2026}), \bibinfo{pages}{1498}.
\newblock
\href{https://doi.org/10.3390/sym18091498}{doi:\nolinkurl{10.3390/sym18091498}}


\bibitem[{U.S. General Services Administration}(2026)]%
        {gsa2026opportunities}
\bibfield{author}{\bibinfo{person}{{U.S. General Services Administration}}.}
  \bibinfo{year}{2026}\natexlab{}.
\newblock \bibinfo{title}{{SAM.gov} Get Opportunities Public {API}, Version 2}.
\newblock \bibinfo{howpublished}{Official public API documentation}.
\newblock
\urldef\tempurl%
\url{https://open.gsa.gov/api/get-opportunities-public-api/}
\showURL{%
\tempurl}
\newblock
\shownote{Accessed 2026-10-11}.


\bibitem[{USAspending.gov}(2025)]%
        {usaspending2025about}
\bibfield{author}{\bibinfo{person}{{USAspending.gov}}.}
  \bibinfo{year}{2025}\natexlab{}.
\newblock \bibinfo{title}{About the Data}.
\newblock \bibinfo{howpublished}{Official data-source and disclosure
  documentation}.
\newblock
\urldef\tempurl%
\url{https://www.usaspending.gov/data/about-the-data-download.pdf}
\showURL{%
\tempurl}
\newblock
\shownote{Last updated 2025-11-19}.


\bibitem[{USAspending.gov}(2026)]%
        {usaspending2026transactions}
\bibfield{author}{\bibinfo{person}{{USAspending.gov}}.}
  \bibinfo{year}{2026}\natexlab{}.
\newblock \bibinfo{title}{Transactions: {/api/v2/transactions/}}.
\newblock \bibinfo{howpublished}{Official API contract}.
\newblock
\urldef\tempurl%
\url{https://github.com/fedspendingtransparency/usaspending-api/blob/277763cd72dc9e5838f52ec4176edbfef79fd5e6/usaspending_api/api_contracts/contracts/v2/transactions.md}
\showURL{%
\tempurl}
\newblock
\shownote{Accessed 2026-10-11}.


\bibitem[{W3C Provenance Working Group}(2013)]%
        {moreau2013provdm}
\bibfield{author}{\bibinfo{person}{{W3C Provenance Working Group}}.}
  \bibinfo{year}{2013}\natexlab{}.
\newblock \bibinfo{booktitle}{\emph{{PROV-DM}: The {PROV} Data Model}}.
\newblock \bibinfo{type}{W3C Recommendation}. \bibinfo{institution}{World Wide
  Web Consortium}.
\newblock
\urldef\tempurl%
\url{https://www.w3.org/TR/2013/REC-prov-dm-20130430/}
\showURL{%
\tempurl}


\bibitem[Wu et~al\mbox{.}(2024)]%
        {wu2024timesensitive}
\bibfield{author}{\bibinfo{person}{Feifan Wu}, \bibinfo{person}{Lingyuan Liu},
  \bibinfo{person}{Wentao He}, \bibinfo{person}{Ziqi Liu},
  \bibinfo{person}{Zhiqiang Zhang}, \bibinfo{person}{Haofen Wang}, {and}
  \bibinfo{person}{Meng Wang}.} \bibinfo{year}{2024}\natexlab{}.
\newblock \showarticletitle{Time-Sensitve Retrieval-Augmented Generation for
  Question Answering}. In \bibinfo{booktitle}{\emph{Proceedings of the 33rd ACM
  International Conference on Information and Knowledge Management}}.
  \bibinfo{publisher}{ACM}, \bibinfo{pages}{2544--2553}.
\newblock
\href{https://doi.org/10.1145/3627673.3679800}{doi:\nolinkurl{10.1145/3627673.3679800}}


\bibitem[Yang et~al\mbox{.}(2025)]%
        {yang2025qwen3}
\bibfield{author}{\bibinfo{person}{An Yang}, \bibinfo{person}{Anfeng Li},
  \bibinfo{person}{Baosong Yang}, \bibinfo{person}{Beichen Zhang},
  \bibinfo{person}{Binyuan Hui}, \bibinfo{person}{Bo Zheng},
  \bibinfo{person}{Bowen Yu}, {et~al\mbox{.}}} \bibinfo{year}{2025}\natexlab{}.
\newblock \bibinfo{title}{{Qwen3} Technical Report}.
\newblock
\showeprint[arxiv]{2505.09388}
\urldef\tempurl%
\url{https://arxiv.org/abs/2505.09388}
\showURL{%
\tempurl}
\newblock
\shownote{Preprint}.


\bibitem[Yehia et~al\mbox{.}(2026)]%
        {yehia2026mempp}
\bibfield{author}{\bibinfo{person}{Ahmad Yehia}, \bibinfo{person}{Aly~O.
  Abdelkareem}, \bibinfo{person}{Islam Ahmed}, \bibinfo{person}{Hesham Omran},
  \bibinfo{person}{Khaled Alashmouny}, \bibinfo{person}{Christian Claudel},
  {and} \bibinfo{person}{Abduallah Mohamed}.} \bibinfo{year}{2026}\natexlab{}.
\newblock \bibinfo{title}{{Mem++}: Non-Destructive Memory for Long-Term
  Organizational {LLM} Agents}.
\newblock
\showeprint[arxiv]{2610.02002}~[cs.CL]
\urldef\tempurl%
\url{https://arxiv.org/abs/2610.02002}
\showURL{%
\tempurl}


\bibitem[Zhang(2026)]%
        {zhang2026tgms}
\bibfield{author}{\bibinfo{person}{Xiaofei Zhang}.}
  \bibinfo{year}{2026}\natexlab{}.
\newblock \bibinfo{title}{{TGMS}: An Agent-Native Bi-Temporal Graph Management
  System}.
\newblock
\showeprint[arxiv]{2607.10265}~[cs.DB]
\urldef\tempurl%
\url{https://arxiv.org/abs/2607.10265}
\showURL{%
\tempurl}


\end{thebibliography}
\appendix
\section{Additional Formal Details}

\subsection{Requested-type aggregation}

For scalar, Boolean, and comparison requests, $\operatorname{Agg}_r$ is defined iff every admitted world yields a defined result and the resulting set is a singleton. It is not computed over a defined-only subset of worlds. For an exact-set request, the query contract specifies whether the requested object is the certain-member intersection, possible-member union, or a complete world-invariant set; the sealed exact-set tasks use the last form unless explicitly labeled otherwise. For interval-bound requests, the contract specifies closed/open endpoints and a maximum uninformative width, again only after every admitted world defines the requested computation. These choices are part of the fixture and cannot be selected after observing a method's output.

\subsection{Status precedence}

The status precedence is deterministic. A malformed or ambiguous lens is handled before source access. With a valid lens, an empty world set caused by mutually unsatisfiable verified constraints yields \texttt{contract\_inconsistency}; an empty set caused by unavailable capability, invalid metadata, or source failure yields \texttt{abstained}. A failed read may still be followed by \texttt{answered} or \texttt{qualified} when retained evidence satisfies the corresponding contract. Otherwise a supported requested-type output yields \texttt{answered}, a sound lower-precision output yields \texttt{qualified}, and the remaining cases abstain with explicit unmet obligations. An arbitrary refusal never counts as a correct answer.

\subsection{Metadata monotonicity boundary}

Adding a sound observation to the same fixed lens can shrink the allowed-world set, while a sound completeness assertion can turn an unknown absence into a closed-world absence. Neither operation may introduce a world excluded by the earlier contract. This set relation does not imply answer monotonicity across different knowledge cutoffs: a retroactive correction observed later creates a different lens and may legitimately change the answer for the same business-valid time.

\subsection{Fixed-lens information and answer precision}

For a fixed completion domain, lens, and computation, let $W$ be the nonempty allowed-world set and let a sound, lens-visible read impose a constraint $R$ with nonempty $W'=W\cap R$. If the computation is defined and constant on $W$, it remains defined with the same value on $W'$. If it is defined throughout $W$ but not constant, its possible-value set can only shrink on $W'$; an enclosing qualification may consequently become more precise. This elementary restriction property is inherited from possible-world semantics, not a new solver result. It does not ensure observed support closure, successful source access, or a budget-feasible answer, and it does not apply when waiting changes the lens or when a new completion domain is introduced.

This gives a query-relative interpretation of read value. A read that separates worlds only on facts irrelevant to $g_{q,r}$ cannot improve its value precision, though it may still discharge a citation obligation. A read set sufficient for an exact value must remove disagreement and undefined outcomes in its realized observation cell and satisfy support closure. It need not reconstruct every fact in every source. Conversely, fewer reads do not imply lower solver or answer-generation cost. These distinctions motivate comparison against same-information temporal/certain-answer controls and reporting acquisition, solving, and generation resources separately.

\subsection{Coordinated controls}

When all sources participate in one transaction or verified snapshot protocol, a system can select their shared commit or snapshot token directly. When rows and change events share a complete commit-ordered history, snapshot--log reconstruction is admissible under the corresponding protocol assumptions. These are stronger-capability cases; their guarantees are not transferred to independent sources that lack the same history.

\section{Reproduction Contract}

The reproduction package is generated from an explicit allowlist. It contains the manuscript source, bibliography, controlled-history generator, mechanism implementation, frozen fixtures and manifests, raw append-only execution records, independent validator, derived tables and figures, and public-source retrieval receipts permitted for redistribution. It excludes planning and internal-review files, credentials, machine-private paths, unrelated manuscripts, and source documents whose terms do not permit redistribution.

Every official run binds a code hash, fixture hash, seed, source catalog, query catalog, method configuration, action arm, threshold set, and output manifest. Re-execution writes a new directory and cannot overwrite retained evidence. The independent validation path reconstructs the complete allocation, rejects missing or duplicate identities, checks that hidden history is absent from runtime records, and recomputes the confirmatory M0/M1 safety, utility, and cost metrics from raw records. Diagnostic-selector metrics are generated from the manifest-bound sealed summary; a separate offline verifier recomputes the public-source metrics. The release checks that all manuscript tables are bound to these validated or manifest-bound inputs.

Exact commands, runtime versions, allocation sizes, public-source qualifications, and expected hashes are recorded in the package README produced with the release candidate. No network service, private product repository, customer dataset, or paid API is required for the controlled reproduction layer.

\paragraph{Completed model layer.}
R3 records and the versioned observable-payload scorer are separate from the controlled mechanism and public-record diagnostic. Offline recomputation checks all 840 amended grades, query/input identities, and full/targeted reference equivalence without generating new model outputs. The affected R1/R2 records and original scorer remain preserved. The manuscript package contains paper sources and aggregate tables; raw calls and the research-code archive are retained by the authors rather than represented as a public endpoint.

\paragraph{Minimal diagnostic review candidate.} A separately allowlisted local candidate contains pseudonymized diagnostic records, metric definitions, expected aggregates, file hashes and a standard-library recomputation script. It recomputes the descriptive tables from those extracted fields without model calls. It is not a public repository, does not reproduce native execution or verify the original meaning of omitted payloads, and does not substitute for the retained source and response receipts. Company code, customer data, account identifiers and prompts are excluded. Dissemination remains a separate author decision.

\end{document}